\documentclass[10pt]{article}
\usepackage[accepted]{tmlr}

\usepackage{amsmath,amsfonts,bm}

\def\eqref#1{equation~\ref{#1}}

\def\1{\bm{1}}

\DeclareMathAlphabet{\mathsfit}{\encodingdefault}{\sfdefault}{m}{sl}
\SetMathAlphabet{\mathsfit}{bold}{\encodingdefault}{\sfdefault}{bx}{n}

\def\gD{{\mathcal{D}}}

\def\gM{{\mathcal{M}}}

\def\gR{{\mathcal{R}}}

\usepackage{microtype}
\usepackage{hyperref}
\usepackage{url}
\usepackage{booktabs}
\usepackage{placeins}
\usepackage{subcaption}

\usepackage{amsmath}
\usepackage{amssymb}
\usepackage{mathtools}
\usepackage{amsthm}

\usepackage{algorithm}
\usepackage{algorithmic}

\usepackage[capitalize,noabbrev]{cleveref}   
\usepackage{enumitem}
\usepackage{amsfonts}
\usepackage{nicefrac}
\usepackage{xcolor}
\usepackage{listings}
\usepackage{makecell}

\newcommand{\algcomment}[1]{\hfill $\triangleright$~#1}

\title{Training-Free Speedup for Retrieval-Augmented Generation with Staged Parallel Speculation}

\author{\name Songwei Dong \email hxt5ap@virginia.edu \\
      \addr Department of Electrical and Computer Engineering\\
      University of Virginia
      \AND
      \name Zihan Chen \email brf3rx@virginia.edu \\
      \addr Department of Electrical and Computer Engineering\\
      University of Virginia
      \AND
      \name Peng Wang \email pw7nc@virginia.edu \\
      \addr Department of Computer Science\\
      University of Virginia
      \AND
      \name Cong Shen \email cong@virginia.edu \\
      \addr Department of Electrical and Computer Engineering\\
      University of Virginia}

\def\month{12}
\def\year{2026}
\def\openreview{\url{https://openreview.net/forum?id=wlf1aaFD6i}}

\begin{document}

\maketitle

\begin{abstract}
Retrieval-augmented generation (RAG) leverages external knowledge bases to enhance the quality of answers produced by large language models (LLMs). However, retrieving relevant documents from large-scale databases can be time-consuming, and existing RAG methods primarily focus on improving accuracy while often overlooking latency. In this paper, we introduce \textit{Staged Parallel Speculation (SPS)}, a training-free RAG framework that achieves substantial latency reduction without sacrificing answer quality. Unlike many prior approaches that rely on task-specific training or model modifications, SPS is a plug-and-play method that requires no changes to the underlying models. Our framework enables the inference and retrieval systems to run in parallel during staged retrieval, thereby eliminating frequent pauses in the inference process and significantly accelerating generation. Furthermore, at each retrieval-generation stage, SPS first uses a model to generate multiple candidate answer chunks in parallel and then selects the most reliable output based on self-consistency among the candidates, thereby further improving answer quality. Extensive experiments across multiple benchmark datasets show that SPS improves performance by 54\% over Standard RAG while maintaining comparable latency and consistently surpasses training-free RAG baselines by achieving higher accuracy with at most 57\% lower mean latency, while still reaching 96\% of the performance of finetuning-based methods, making it a practical choice for deployment in latency-sensitive applications such as agentic systems, enterprise knowledge management, or healthcare support.
\end{abstract}

\section{Introduction}

Large language models (LLMs) have achieved remarkable success in natural language processing, excelling in tasks like text generation, translation, and question answering \citep{NEURIPS2020_1457c0d6,izacard-grave-2021-leveraging}. However, they face key challenges in knowledge-intensive problems. They are prone to factual errors or hallucinations, in which generated information appears plausible but is incorrect \citep{karpukhin-etal-2020-dense}. Furthermore, their reliance on static training data leads to knowledge obsolescence, especially in rapidly evolving domains \citep{gao2024retrievalaugmentedgenerationlargelanguage}. 

Retrieval-Augmented Generation (RAG) has emerged as an effective paradigm to mitigate the limitations of traditional large language models in knowledge-intensive tasks by integrating external knowledge retrieval with language generation \citep{10.5555/3495724.3496517}. By retrieving relevant documents and incorporating them with the question as input, RAG significantly reduces factual inaccuracies and helps address knowledge obsolescence~\citep{cheng2025surveyknowledgeorientedretrievalaugmentedgeneration}. Most existing RAG research has primarily focused on improving answer accuracy \citep{xie2024adaptivechameleonstubbornsloth,feng2024knowledgecardfillingllms,su2024dragindynamicretrievalaugmented}. These approaches often rely heavily on additional fine-tuning—either to enhance retrieval quality or to strengthen how LLMs leverage retrieved information. However, such tuning-based methods are costly, time-intensive, and risk reinforcing biases inherent in training data~\citep{bommasani2022opportunitiesrisksfoundationmodels,ravaut2025comprehensivesurveycontaminationdetection}. Beyond accuracy, RAG adds latency at several distinct points. \emph{Retrieval} encodes the query, searches the corpus by embedding similarity, and fetches the top-ranked documents. Generation then comprises \emph{prefill}, which processes the question, the retrieved documents, and any answer generated so far in parallel across input tokens, and autoregressive \emph{decoding}, which produces new tokens one at a time. Long retrieved contexts mainly increase prefill cost and also raise the per-token attention cost during decoding~\citep{ma2024megalodonefficientllmpretraining,ding2023longnetscalingtransformers1000000000}, whereas the sequential dependency of decoding remains regardless of context length. When retrieval and generation execute sequentially, the generator waits until retrieval completes, so retrieval time adds directly to end-to-end latency. Methods that choose among candidate answers incur a further cost when selection relies on generative verification, which requires another model to prefill and decode over the candidates. Efficient RAG therefore needs to reduce retrieval waiting time, context-dependent generation cost, and selection overhead. The issue becomes especially pressing in agentic AI systems~\citep{peng2025hexgentext2sqloptimizingllminference,ruan2025asteriasemanticawarecrossregioncaching}, where autonomous decision-making and tool use are executed at scale: in such settings, reducing inference delay directly improves throughput and yields tangible economic benefits, making efficiency just as crucial as accuracy~\citep{kim2025costdynamicreasoningdemystifying,belcak2025smalllanguagemodelsfuture}.

In this work, we propose Staged Parallel Speculation (SPS), an efficient RAG framework that \textit{requires no additional training and significantly reduces end-to-end latency without sacrificing answer accuracy}. SPS produces the answer in stages of one fixed-size chunk each; we use \emph{generation-stage latency} for the complete method-specific branch that produces a chunk, including document processing, prefill and decoding of candidates, and candidate selection. SPS addresses each latency source with a separate mechanism. First, and most importantly, \emph{staged retrieval} updates evidence as the answer evolves, and retrieval for the next stage runs concurrently with the current generation stage. This hides part of the retrieval time behind generation at the cost of a one-chunk evidence delay; the initial retrieval remains blocking, and the two branches synchronize at each stage boundary. Second, we cluster the retrieved documents by content similarity and sample one document per cluster to form shorter, diverse subsets (5 of the 10 retrieved documents in our experiments). Each candidate therefore prefills a shorter input and attends to a shorter context during decoding, although decoding within a candidate remains autoregressive and generating several candidates increases aggregate computation. Third, an embedding model selects the candidate most semantically consistent with the others, replacing the generative verification by a larger model used in the evaluated Speculative RAG configurations. Our main contributions are summarized as follows:
\

\begin{itemize}[leftmargin=*]\itemsep=0pt
    \item We propose Staged Parallel Speculation, a \textit{training-free} RAG framework that substantially reduces end-to-end latency without sacrificing accuracy.
    \item SPS combines retrieval--generation overlap, document-subset sampling, and embedding-based self-consistency selection to reduce retrieval waiting time, prefill and context-dependent decoding cost, and candidate-selection overhead, respectively, without additional training.
    \item Extensive experiments on multiple QA benchmarks show that SPS reduces dataset-level average latency by up to 57\% while consistently outperforming \emph{all} training-free baselines. Despite requiring no additional training, SPS achieves accuracy comparable to fine-tuning–based Self-RAG (up to 96\% of its average performance across benchmarks), and in some settings even exceeds fine-tuning–based methods such as CRAG and Self-CRAG.
\end{itemize}

\section{Staged Parallel Speculation}

\textbf{Problem Setup.} In Staged Parallel Speculation, each entry can be represented as $(Q,\gD,R,C,A)$. Given a question $Q$ that requires additional external knowledge, our goal is to produce the correct answer $A$, where $\gD$ is the document collection. Let $C_t=(c_1,c_2,\ldots,c_t)$ denote the generated answer chunks. An initial blocking retrieval produces $R_0=\gR(Q,\varnothing)$, which is used to generate $c_1$. At each subsequent step $i\geq2$, the language model $\gM$ generates $c_i$ using $R_{i-2}$ and $C_{i-1}$, while the retrieval model $\gR$ concurrently retrieves $R_{i-1}$ using $Q$ and $C_{i-1}$. The two operations synchronize at the end of the step so that $R_{i-1}$ is available for the next generation step. After $T$ rounds, the final answer is $C_T$.
The primary design objective is to ensure that $C_T$ is factually consistent with the ground-truth answer $A$, while significantly improving the efficiency of the generation process.

\begin{figure}[t]
  \centering
  \includegraphics[width=\linewidth]{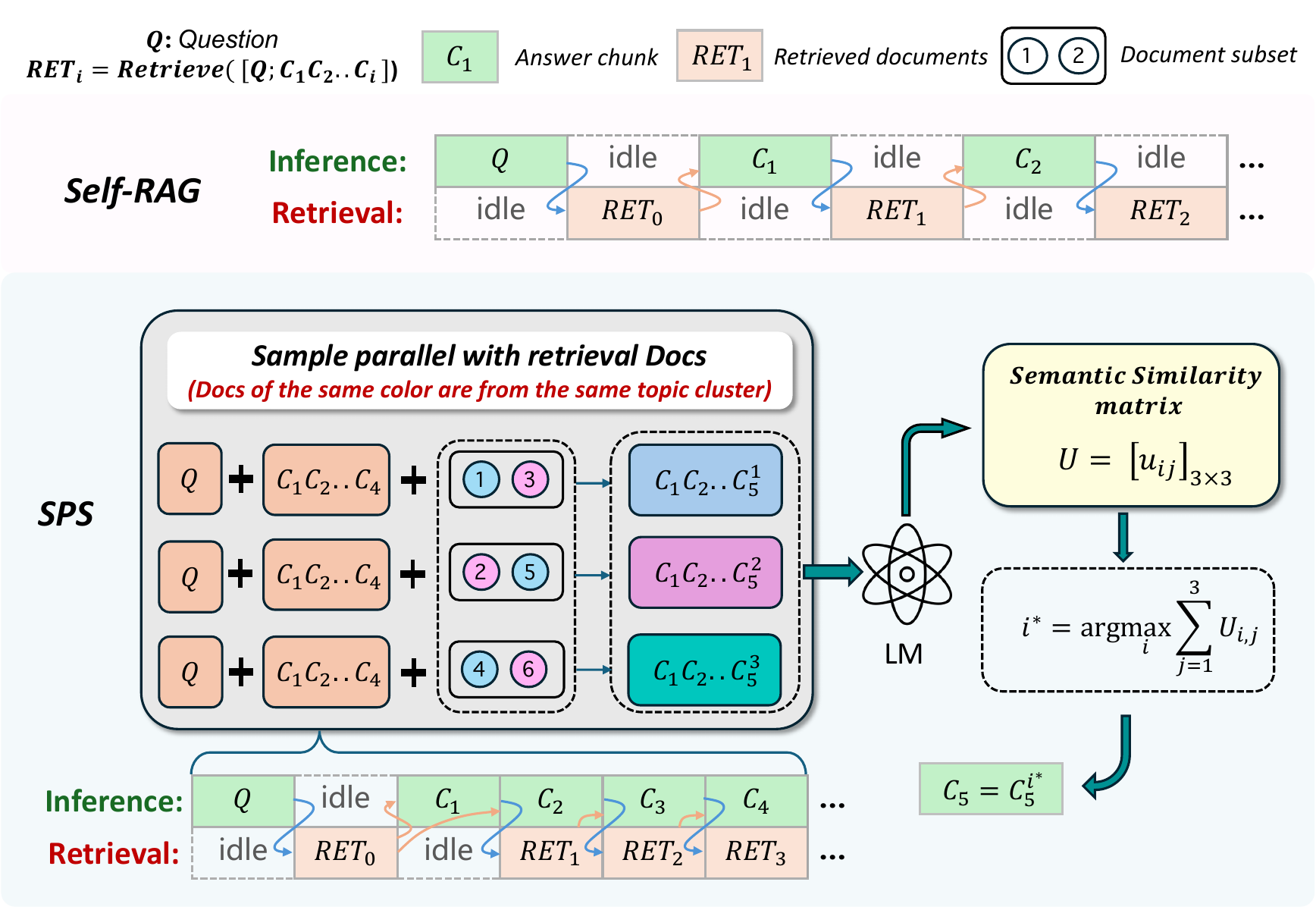}  
  \caption{Comparison of Self-RAG and our proposed SPS. Unlike Self-RAG~\citep{asai2024selfrag}, which performs retrieval sequentially and incurs frequent idle time, SPS parallelizes retrieval with inference and employs multi-perspective sampling with self-consistency selection, thereby reducing latency while maintaining answer quality.}
  \label{SPS}
\end{figure}

\begin{algorithm}[ht]
\caption{Staged Parallel Speculation}
\label{alg:SPS}
\let\AND\relax
\begin{algorithmic}[1]

\STATE \textbf{Data description:} Question $Q$, answer sequence
$C_t=(c_1,\dots,c_t)$, retrieved documents
$R=(r_1,\dots,r_n)$, number of subsets $m$, number of
documents per subset $k$, retrieval model $\gR$, and
generation model $\gM$

\STATE \textbf{Internal state:} $h_{\mathrm{ret}}$, the handle of an outstanding asynchronous retrieval request; $h_{\mathrm{ret}}=\varnothing$ means that no request is active
\STATE \textbf{Result:} Completed answer sequence $C$

\STATE \textbf{Initialize:}
$C\gets\varnothing$, $h_{\mathrm{ret}}\gets\varnothing$

\STATE $R\gets\gR(Q,\varnothing)$
\algcomment{Blocking initial retrieval}

\REPEAT

  \IF{$C\neq\varnothing$}
    \STATE $h_{\mathrm{ret}}\gets\gR.\mathrm{async\_retrieve}(Q,C)$
    \algcomment{Retrieve documents for the next stage}
  \ENDIF

  \STATE Cluster the documents in the current $R$ into $k$ groups:
  \STATE \hspace{1.5em}
  $\{g_1,\dots,g_k\}\gets
  \mathrm{Cluster}(r_1,\dots,r_n)$

  \FOR{$j=1$ to $m$}
    \STATE $s_j\gets\varnothing$
    \FOR{$i=1$ to $k$}
      \STATE $s_j\gets s_j\cup
      \{\mathrm{random.sample}(g_i)\}$
    \ENDFOR
  \ENDFOR

  \FOR{$s_j\in\{s_1,\dots,s_m\}$
        \textbf{(in parallel)}}
    \STATE $c_{t+1}^j\gets
    \gM.\mathrm{generate}(C,s_j)$
    \algcomment{Generation overlaps with asynchronous retrieval}
  \ENDFOR

  \STATE Form the candidate answers
  $\{[C,c_{t+1}^j]\mid 1\leq j\leq m\}$

  \STATE
  $U_{i,j}\gets
  \mathrm{sim}_{\cos}
  \bigl(
  \mathrm{emb}[C;c_{t+1}^i],
  \mathrm{emb}[C;c_{t+1}^j]
  \bigr)$,
  $\quad U\in\mathbb{R}^{m\times m}$

  \FOR{$i=1$ to $m$}
    \STATE
    $\mu_i\gets\frac{1}{m}
    \sum_{j=1}^{m}U_{i,j}$
    \algcomment{Average similarity of the $i$-th candidate}
  \ENDFOR

  \STATE $j^*\gets\arg\max_j\mu_j$

  \STATE $C\gets[C,c_{t+1}^{j^*}]$
  \algcomment{Select the most consistent candidate}

  \IF{$h_{\mathrm{ret}}\neq\varnothing$}
    \STATE $\mathrm{wait}(h_{\mathrm{ret}})$
    \algcomment{Synchronize before the next stage}
    \STATE $R\gets\gR.\mathrm{result}(h_{\mathrm{ret}})$
    \STATE $h_{\mathrm{ret}}\gets\varnothing$
  \ENDIF

\UNTIL{EOS token in $C$}

\end{algorithmic}
\end{algorithm}
\subsection{Overview}

We propose Staged Parallel Speculation, a RAG framework that focuses on improving efficiency under a training-free setting. As illustrated in \Cref{SPS}, the inference and retrieval systems operate concurrently within each retrieval-generation stage and synchronize before the next stage begins. At each stage, after generating multiple draft chunks, we append each new chunk to the current answer sequence to form a set of complete draft answers. We then apply self-consistency by selecting the draft answer most semantically similar to the others and use it as the updated answer sequence for the next generation step. This process is repeated iteratively until the final answer is fully generated. \footnote{We also provide a simple example in Appendix \ref{appx:staged-retrieval-example} to illustrate how staged retrieval works and a case study in Appendix \ref{appx:case-study} to help to better understand the operating mechanism of SPS.}

Specifically, as summarized in \Cref{alg:SPS}, SPS maintains an asynchronous retrieval handle $h_{\mathrm{ret}}$, where $h_{\mathrm{ret}}=\varnothing$ indicates that no retrieval request is active \textbf{(Line 2)}. The answer sequence $C$ and $h_{\mathrm{ret}}$ are initialized as empty \textbf{(Line 4)}. Because no previously retrieved documents are available, SPS first performs a blocking retrieval using $Q$ to obtain the initial document set $R$ \textbf{(Line 5)}, after which the main loop begins \textbf{(Line 6)}. From the second stage onward, SPS launches a non-blocking retrieval conditioned on $Q$ and the current $C$ to obtain documents for the next stage \textbf{(Lines 7--9)}.

The documents in the current $R$ are clustered into $k$ groups, and $m$ document subsets $s_j$ are constructed by sampling one document from each cluster \textbf{(Lines 10--17)}. Each subset, together with the current answer sequence $C$, is fed to the LLM to generate a candidate next chunk $c_{t+1}^j$, with all $m$ candidates generated in parallel while retrieval proceeds asynchronously \textbf{(Lines 18--20)}. The resulting chunks are combined with $C$ to form $m$ candidate answers \textbf{(Line 21)}. We compute their pairwise similarity matrix using an embedding model \textbf{(Line 22)} and obtain each candidate's score by averaging the corresponding matrix row \textbf{(Lines 23--25)}. The highest-scoring candidate is selected and appended to $C$ \textbf{(Lines 26--27)}. If an asynchronous retrieval request is active, SPS waits for it to finish, updates $R$ with the completed result, and clears the handle before the next stage begins \textbf{(Lines 28--32)}. This process repeats until an $EOS$ token appears in $C$ \textbf{(Line 33)}. We next present SPS by its key components: multi-perspective sampling, stagewise parallel retrieval–inference, and self-consistency selection.

\subsection{Multi-Perspective Sampling}
For constructing diverse subsets from the retrieved documents, we follow the approach proposed by \citet{wang2024speculativeragenhancingretrieval}. Specifically, we first use an open-source embedding model to compute embedding vectors for the textual content of all retrieved documents.
\begin{align}
\text{emb}(r_1), \ldots, \text{emb}(r_n) &= \mathcal{E}(r_1, \ldots, r_n) \label{eq:embedding}
\end{align}

where $\mathcal{E}$ is an open-source embedding model that embeds the document content into a vector representation; $\text{emb}(r_i)$ is the embedding for the retrieved document $r_i$. After obtaining the embeddings, we apply K-means clustering to divide the documents into $k$ groups. We then sample one document from each group into a document subset $s$ so each subset contains $k$ documents of diverse contents. In total, we construct $m$ subsets for parallel inference.
\begin{align}
\{\mathbf{g}_1, \ldots, \mathbf{g}_k\} = \mathbf{K\text{-}Means}(\text{emb}(r_1), \ldots, \text{emb}(r_n)) \label{eq:kmeans} \\
s = \left\{ \texttt{random.sample}(g) \;\middle|\; g \in \{\mathbf{g}_i\}_{1}^{k} \right\} \label{eq:subset}
\end{align}

The retrieved documents may contain diverse content due to the ambiguity inherent in the query. Constructing subsets in this manner helps reduce redundancy and promote diversity among the documents used for answer draft generation.

\subsection{Parallelism}
\label{sec:parallelism}
PipeRAG~\citep{jiang2024piperagfastretrievalaugmentedgeneration} parallelizes the retrieval and generation modules to reduce latency.
To adapt this idea to LLM-based RAG, SPS introduces a stagewise dense retrieval design that conditions retrieval on the full question and accumulated answer history.
This enables history-aware, semantically richer retrieval in a fully plug-and-play manner, without any additional training or architectural changes.

As illustrated in \Cref{SPS}, before the answer sequence is generated, the retrieval system first uses the question as the initial retrieval query, and the retrieved documents are denoted as $RET_0$. $RET_0$ is then used to generate the first two answer chunks, $C_1$ and $C_2$.
While the inference system is generating chunk $C_1$, the retrieval system remains idle. During the generation of chunk $C_2$, the retrieval system runs in parallel to retrieve documents based on the current context $[Q;C_1]$, resulting in $RET_1$. $RET_1$ is subsequently used for generating chunk $C_3$, while the retrieval system concurrently performs retrieval for $RET_2$ during the generation of chunk $C_3$. This process continues iteratively until the entire answer sequence is generated.

With synchronous retrieval, generating \(C_3\) can immediately use \(RET_2\), retrieved from the context up to \(C_2\). SPS instead uses \(RET_1\) for \(C_3\), introducing a one-chunk evidence delay that enables retrieval--generation overlap.

For stages with concurrent retrieval, let $T_i^{\mathrm{ret}}$ be retrieval latency and $T_i^{\mathrm{gen}}$ the latency of the complete generation branch, including document processing, parallel candidate generation, and semantic-consistency selection. Serial execution takes approximately $T_i^{\mathrm{ret}}+T_i^{\mathrm{gen}}$, whereas an overlapped SPS stage takes approximately $\max(T_i^{\mathrm{ret}},T_i^{\mathrm{gen}})$. The initial blocking retrieval and first-chunk generation execute sequentially, and all synchronization waiting remains part of measured end-to-end latency.

\subsection{Self-consistency Selection}
We leverage self-consistency to evaluate draft answers. Specifically, after generating 
$m$ draft chunks, we append each of them to the current answer sequence to form $m$ draft answers $\{ [C, c_{t+1}^j] \mid 1 \le j \le m \}$. We then encode these draft answers using an embedding model and compute a cosine similarity matrix:
\begin{align}
U_{i,j} = \mathrm{sim}_{\cos}(\mathrm{emb}[C; c_{t+1}^i],\ \mathrm{emb}[C; c_{t+1}^j]),\quad U \in \mathbb{R}^{m \times m}
\label{eq:similarity}
\end{align}

The similarity score for each draft answer is obtained by averaging its corresponding row (or column) in the matrix: $\mu_i \gets \frac{1}{m} \sum_{j=1}^m U_{i,j}$, then the draft answer with the highest similarity score is selected to update the answer sequence for the next generation step:

\begin{equation}
j^* = \arg\max_j \mu_j, \; C \gets [C, c_{t+1}^{j^*}] \label{eq:argmax}
\end{equation}

In our case, the additional overhead comes from using an embedding model to encode the answer sequences and compute cosine similarity scores between them. Compared to Speculative RAG, which generates additional rationales and relies on a large verifier model, our approach is substantially more efficient, as the embedding model is significantly smaller, leading to lower memory usage and reduced runtime.

\paragraph{Relation to prior work.}
Document-subset drafting and consistency-based answer selection have each been explored in prior work: SPS constructs subsets following Speculative RAG~\citep{wang2024speculativeragenhancingretrieval}, and its selection rule builds on self-consistency~\citep{wang2023selfconsistency,chen2023universal}. SPS pairs the two at every chunk-level stage, and the pairing matters. Drafts generated from different document subsets act as partially independent views of the evidence, so agreement among them is a stronger reliability signal than agreement among samples drawn from the same context. Conversely, diverse subsets on their own produce some drafts grounded in less relevant documents, and consistency-based selection filters these out without a trained verifier. \Cref{sec:ablation-studies} quantifies the contribution of each component and of their combination.

\section{Experiments}
\subsection{Tasks and Datasets}
We evaluate our proposed SPS framework on five standard retrieval-augmented generation benchmarks: PubHealth~\citep{zhang2023interpretableunifiedlanguagechecking}, ARC-Challenge~\citep{clark2018thinksolvedquestionanswering}, TriviaQA-unfiltered~\citep{joshi-etal-2017-triviaqa}, PopQA~\citep{mallen-etal-2023-trust}, and ALCE-ASQA~\citep{gao2023enablinglargelanguagemodels}. 
These datasets span a diverse range of knowledge-intensive tasks, including short-form, long-form, and closed-set question answering. All experiments are conducted in a zero-shot setting, where models receive task instructions without access to any in-context examples~\citep{wei2022finetuned}. Detailed evaluation setups, including the test-time prompts and metrics, are provided in Appendix \ref{exp-details}.

\subsection{Baselines}
\label{sec:baselines}
\paragraph{Standard RAG}
We construct standard RAG by concatenating retrieved documents into the prompt (Appendix~\ref{appx:tasks-prompts}). We evaluate Mistral-7B,~\citep{jiang2023mistral7b}, and Alpaca-7B/13B~\citep{dubois2024alpacafarmsimulationframeworkmethods}, using official system prompts when available, and include Toolformer~\citep{schick2023toolformerlanguagemodelsteach} and SAIL~\citep{luo2023sailsearchaugmentedinstructionlearning} from \citet{asai2024selfrag}.

We additionally evaluate Standard RAG + Self-Consistency with Mistral-7B as a training-free baseline.

\paragraph{Dynamic RAG}
We include DRAGIN~\citep{su2024dragindynamicretrievalaugmented}, FLARE-direct~\citep{jiang2023activeretrievalaugmentedgeneration}, RaLMSpec~\citep{zhang2024acceleratingretrievalaugmentedlanguagemodel}, and Pipe-style RAG as training-free baselines for retrieval during generation, all using Mistral-7B. DRAGIN adapts retrieval timing and query formulation to the model's information needs, while FLARE-direct uses a predicted next sentence to trigger retrieval when low-confidence tokens occur and then regenerates that sentence. RaLMSpec accelerates iterative retrieval-augmented generation through speculative retrieval and batched verification; its configuration under our setup is described in Appendix~\ref{appx:retrieval-settings}.

PipeRAG~\citep{jiang2024piperagfastretrievalaugmentedgeneration} parallelizes retrieval and generation on top of RETRO~\citep{Borgeaud2021ImprovingLM}, but relies on jointly trained encoder–decoder models and is not directly compatible with decoder-only LLMs. For fair comparison, we implement a decoder-only LLM variant using the same retriever as other baselines, performing staged retrieval and chunk-wise generation. It shares SPS's query-construction rule, using the question for the initial retrieval and the question concatenated with the answer generated so far for subsequent retrievals, as well as SPS's one-chunk evidence delay. Unlike SPS, it places all ten retrieved documents in a single generation stream, without candidate generation or selection.

\paragraph{Self-Reflective and Corrective RAG}
Self-RAG~\citep{asai2024selfrag} and CRAG~\citep{yan2024correctiveretrievalaugmentedgeneration} enhance RAG via improved retrieval quality. CRAG employs an external evaluator to refine retrieved documents, while Self-RAG uses instruction tuning to generate self-reflection signals for adaptive retrieval and filtering. Self-CRAG combines these mechanisms. We report results of Self-RAG, CRAG, and Self-CRAG (Mistral-7B) from \citet{wang2024speculativeragenhancingretrieval}.

\paragraph{Speculative RAG}
Speculative RAG \citep{wang2024speculativeragenhancingretrieval} is a recent state-of-the-art RAG framework that incorporates the idea of speculative decoding to accelerate answer generation. It employs a small draft model to generate multiple candidate answers, which are then verified by a larger model to select the final output. We include Speculative RAG as a competitive baseline in our comparison. For fine-tuned Speculative RAG, we report results from \citet{wang2024speculativeragenhancingretrieval}, as its official code and training data were unavailable to us when conducting these experiments. We separately evaluate a local training-free implementation under the shared setup in Section~\ref{sec:experimental-settings}.

\begin{table*}[t]
  \caption{Overall experiment results on five tasks. * marks results taken from prior work, with sources identified in Section~\ref{sec:baselines}. - indicates numbers that are not reported by the original papers or are not applicable.  em, rg, mau, denote str-em, ROUGE (correctness); MAUVE (fluency).}
  \centering
  \label{tab:performance}
  \resizebox{\textwidth}{!}{%
  \begin{tabular}{lccccccc}
    \toprule
    & \multicolumn{2}{c}{Short-form}
    & \multicolumn{2}{c}{Closed-set}
    & \multicolumn{3}{c}{Long-form generations} \\
    \cmidrule(lr){2-3} \cmidrule(lr){4-5} \cmidrule(lr){6-8}
    RAG Method
      & PopQA     & TQA
      & Pub       & ARC
      & \multicolumn{3}{c}{ASQA} \\
    & (acc)     & (acc)
      & (acc)     & (acc)
      & (em)    & (rg)
      & (mau)     \\
    \midrule
    \multicolumn{8}{l}{\textbf{Fine-tuning based methods}} \\
    \multicolumn{8}{l}{\hspace{1em}\textit{Standard RAG}} \\
    \hspace{3em}Toolformer*$_{\text{6B}}$~\citep{schick2023toolformerlanguagemodelsteach}     & -      & 48.8   & -      & -         & -      & -      & -          \\
    \hspace{3em}SAIL*$_{\text{7B}}$~\citep{luo2023sailsearchaugmentedinstructionlearning}           & -      & -      & 69.2   & 48.4   & -      & -      & -          \\
    \multicolumn{8}{l}{\textit{\hspace{1em}Self-Reflective RAG \& Corrective RAG}} \\
    \hspace{3em}Self-RAG*$_{\text{Mistral-7B}}$~\citep{asai2024selfrag}   & 52.68 & 64.84   & 72.44 & 74.91     & -   & -   & -   \\
    \hspace{3em}CRAG*$_{\text{Mistral-7B}}$~\cite{yan2024correctiveretrievalaugmentedgeneration}   &49.46 & 59.03   & 59.04 & 74.84     & -   & -   & -   \\
    \hspace{3em}Self-CRAG*$_{\text{Mistral-7B}}$~\cite{yan2024correctiveretrievalaugmentedgeneration}   & 56.11 & 65.43   & 72.85 & 75.26     & -  & -   & -   \\
    \multicolumn{8}{l}{\textit{\hspace{1em}Speculative RAG}~\citep{wang2024speculativeragenhancingretrieval}} \\
    \hspace{3em}$\mathcal{M}_{\text{Verifier-Mistral-7B}}+ \mathcal{M}_{\text{Drafter-7B}}$*   & 56.75  & 73.91 & 75.79   & 76.19   & -   & -   & -    \\
    \hspace{3em}$\mathcal{M}_{\text{Verifier-Mixtral-8$\times$7B}}+ \mathcal{M}_{\text{Drafter-7B}}$*   & 57.54  & 74.24 & 76.60   & 80.55   & -   & -   & -    \\
    \midrule
    \multicolumn{8}{l}{\textbf{Training free methods}}\\
    \multicolumn{8}{l}{\textit{\hspace{1em}Standard RAG}} \\
    \hspace{3em}Alpaca$_{\text{7B}}$ \citep{dubois2024alpacafarmsimulationframeworkmethods}         & 40.96   & 43.56   & 38.94   & 44.39     & 24.97   & 23.11   & 25.24      \\
    \hspace{3em}Alpaca$_{\text{13B}}$ \citep{dubois2024alpacafarmsimulationframeworkmethods}       & 46.10   & 64.38   & 55.34   & 57.63    & 26.62   & 24.34   & 33.83      \\
    \hspace{3em}Mistral$_{\text{7B}}$~\citep{jiang2023mistral7b}      & 32.59   & 53.50   & 35.26   & 43.51     &  25.42  & 23.87   & 44.76      \\
    \hspace{3em}Mistral-Instruct$_{\text{7B}}$~\citep{jiang2023mistral7b}      & 42.03   & 65.83   & 43.16  & 47.61     &  26.19  & 24.92   & 46.41      \\
    \hspace{3em}Mistral$_{\text{7B}}$ + Self-Consistency & 38.97 & 59.67 & 37.69 & 50.94 & 26.42 & 25.37 & 49.76 \\

    \multicolumn{8}{l}{\textit{\hspace{1em}Dynamic RAG}} \\
    \hspace{3em}DRAGIN$_{\text{Mistral-7B}}$~\citep{su2024dragindynamicretrievalaugmented} & 38.81 & 58.75 & 38.40 & 47.35 & 25.99 & 24.87 & 47.83 \\
    \hspace{3em}FLARE-direct$_{\text{Mistral-7B}}$~\citep{jiang2023activeretrievalaugmentedgeneration} & 39.96 & 60.74 & 39.82 & 50.60 & 26.34 & 24.12 & 46.92 \\
    \hspace{3em}RaLMSpec$_{\text{Mistral-7B}}$~\citep{zhang2024acceleratingretrievalaugmentedlanguagemodel} & 36.03 & 56.85 & 37.49 & 45.39 & 25.26 & 24.04 & 45.68 \\

    \hspace{3em}Pipe-Style RAG$_{\text{Mistral-7B}}$~\citep{jiang2024piperagfastretrievalaugmentedgeneration}   & 32.47  & 54.16 & 34.19   & 41.28   & 25.23   & 24.71   & 42.37    \\
    
    \multicolumn{8}{l}{\textit{\hspace{1em}Speculative RAG}~\citep{wang2024speculativeragenhancingretrieval}} \\
    \hspace{3em}$\mathcal{M}_{\text{Verifier-Mistral-7B}}+ \mathcal{M}_{\text{Mistral-7B}}$   & 34.63  & 57.51 & 38.16   & 47.38   & 25.07   & 25.74   & 54.12    \\
    \hspace{3em}$\mathcal{M}_{\text{Verifier-Mixtral-8$\times$7B}}+ \mathcal{M}_{\text{Mistral-7B}}$   & 39.37  & 60.49 & 42.52   & 49.31   & 25.49   & 27.94   & 56.72    \\
    \multicolumn{8}{l}{\textit{\hspace{1em}SPS (Ours)}} \\
    \hspace{3em}SPS$_{\text{Alpaca-7B}}$   & 48.39  & 67.87 & 59.17   & 65.96   & 28.38   & 34.30   & 61.79    \\
    \hspace{3em}SPS$_{\text{Mistral-7B}}$   & 50.11  & 68.12 & 64.35   & 71.76   & 26.84   & 31.52   & 63.81    \\
    \bottomrule
  \end{tabular}
  }
\end{table*}

\subsection{Experimental settings}
\label{sec:experimental-settings}
We use open-source models $\text{Alpaca}_{\text{7B}}$, $\text{Mistral}_{\text{7B}}$ (v0.1), and $\text{Mistral-Instruct}_{\text{7B}}$ (v0.1) for answer generation, without applying any additional fine-tuning or modifications. All models are evaluated in a zero-shot setting.
To encode both the retrieved documents and the draft answers, we adopt a lightweight embedding model, \texttt{bge-large-en-v1.5} \citep{bge_embedding}. Locally evaluated methods use greedy decoding (temperature = 0), except Standard RAG + Self-Consistency, which samples five answers at temperature 0.8 to avoid identical greedy candidates. We use a default chunk size of 50 tokens for chunk-based methods.

For local comparisons, we use \textbf{Contriever-MS MARCO} \citep{izacard2022unsupervised}, the 2018 English Wikipedia corpus, and top-10 retrieval on all five datasets. SPS and our local training-free Speculative RAG implementation both use five subsets of five documents ($k=m=5$) and generate five candidates. These shared settings align local comparisons but do not reproduce every original configuration; method-specific differences are summarized in Appendix~\ref{appx:retrieval-settings}. Details of hyperparameter selection are provided in Appendix~\ref{appx:hyperparameter}.

\subsection{Performance Analysis}
Our main experiments focus on medium-scale models due to limited resources. We additionally evaluate larger models to assess scalability, with results reported in Appendix~\ref{appx:larger-model-results}.

\paragraph{Comparison with training-free baselines.}
\Cref{tab:performance} shows that SPS consistently outperforms Standard RAG across different backbones and tasks. Notably, SPS with Alpaca-7B surpasses Standard RAG with Alpaca-13B on every benchmark, including by 3.49 percentage points on TriviaQA and 8.33 percentage points on ARC-Challenge, despite using a smaller model. Compared with the Pipe-style RAG baseline, SPS consistently achieves higher accuracy, with a margin of up to 30.48 percentage points on ARC-Challenge. Against \emph{training-free} Speculative RAG, \textsc{SPS}$_{\text{Mistral-7B}}$ improves PopQA accuracy by 10.74 percentage points over the configuration with a Mixtral-8$\times$7B verifier and a Mistral-7B drafter, and also improves ASQA correctness and fluency. We attribute these gains to SPS's training-free self-consistency selection over parallel drafts: when no tuning is allowed, a learned drafter-verifier pair is less reliable, whereas SPS directly exploits semantic agreement among candidates without relying on trained rationale quality.

With the same Mistral-7B backbone, SPS outperforms DRAGIN, FLARE-direct, and RaLMSpec on all seven reported metrics. Relative to DRAGIN, the accuracy gains range from 9.37 to 25.95 percentage points. On ASQA, SPS achieves a str-em score of 26.84, exceeding DRAGIN (25.99), FLARE-direct (26.34), and RaLMSpec (25.26), while also attaining higher ROUGE-L and MAUVE than all three baselines.

SPS also outperforms Standard RAG + Self-Consistency on all seven reported metrics. Its accuracy gains range from 8.45 to 26.66 percentage points across the four accuracy benchmarks, while its ASQA gains are 0.42 in str-em, 6.15 in ROUGE-L, and 14.05 in MAUVE.

\paragraph{Gains on long-form generation.}
The gains of SPS are largest on the short-form and closed-set tasks and smaller in str-em on ASQA. ASQA is a challenging long-form task that requires a single response to cover multiple interpretations of an ambiguous question, and the 7B backbones used in our main experiments achieve low str-em on it: all training-free methods in \Cref{tab:performance} score between 24.97 and 28.38, leaving limited room to separate methods on this metric. Differences are clearer on the other two ASQA metrics. With Mistral-7B, SPS improves over Standard RAG by 7.65 in ROUGE-L and 19.05 in MAUVE, and with Alpaca-7B by 11.19 and 36.55, respectively.

\paragraph{Comparison with fine-tuning-based baselines.}
As illustrated in \Cref{tab:performance}, even when compared against strong fine-tuned baselines, SPS achieves comparable or superior performance. Under the same Mistral-7B backbone, SPS outperforms CRAG by 9.09 percentage points, Self-RAG by 3.28 percentage points, and Self-CRAG by 2.69 percentage points on TriviaQA. It trails Speculative RAG with a fine-tuned 7B drafter and a Mistral-7B verifier by only 5.79 percentage points. SPS consistently outperforms CRAG on PopQA, TriviaQA, and PubHealth, and further surpasses Self-CRAG on TriviaQA. These results highlight that SPS not only closes the performance gap with fine-tuning-based approaches but, in several cases, surpasses them. This demonstrates that SPS provides a practical and deployment-friendly alternative that avoids the cost and complexity of additional training while maintaining strong answer quality.

\begin{figure*}[t]
  \centering
  \includegraphics[width=\linewidth]{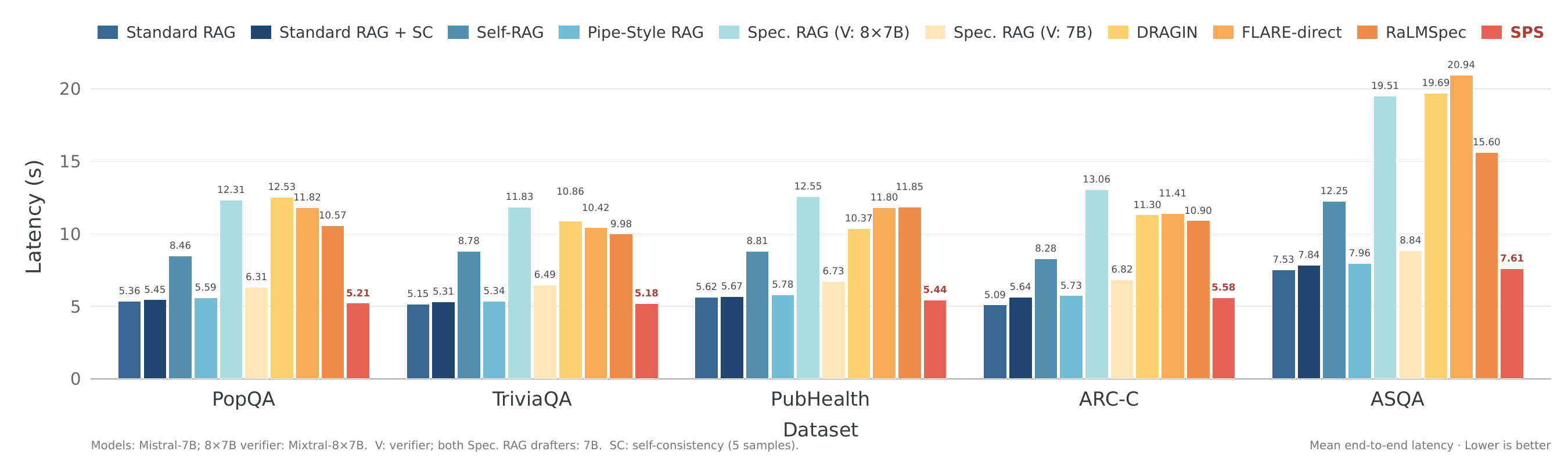}  
  \caption{Latency analysis of Standard RAG, Standard RAG + Self-Consistency (SC, five samples), Self-RAG, Pipe-Style RAG, Speculative RAG with either $\text{Mixtral}_{\text{8$\times$7B}}$ or $\text{Mistral}_{\text{7B}}$ as verifier (both using $\text{Mistral}_{\text{7B}}$ as drafter), DRAGIN, FLARE-direct, RaLMSpec, and SPS on PopQA, TriviaQA, PubHealth, ARC-Challenge and ALCE-ASQA.}
  \label{latency}
\end{figure*}

\subsection{Latency Analysis}
We conduct latency experiments on a server with an AMD Ryzen Threadripper PRO 5975WX CPU and 4 NVIDIA RTX 6000 Ada GPUs, comparing Standard RAG, Standard RAG + Self-Consistency, Self-RAG, Pipe-style RAG, Speculative RAG, DRAGIN, FLARE-direct, RaLMSpec, and SPS across PopQA, TriviaQA, PubHealth, ARC-Challenge, and ALCE-ASQA. For each method and dataset, we measure the end-to-end latency for each question, including both retrieval and generation, and report the average across all questions in the dataset.

Standard RAG, Standard RAG + Self-Consistency, Self-RAG, Pipe-style RAG, DRAGIN, FLARE-direct, RaLMSpec, and SPS use Mistral-7B. Speculative RAG uses a Mistral-7B drafter with two verifier configurations, reported separately: Mixtral-8$\times$7B, its best configuration, and Mistral-7B. The methods shown in \Cref{latency} retrieve top-10 documents. Standard RAG, Standard RAG + Self-Consistency, Pipe-style RAG and Self-RAG include all retrieved documents in the prompt; Speculative RAG and SPS use $k=5$, $m=5$. For Speculative RAG and SPS, we use batch inference (batch size = 5) for parallel drafting. SPS incurs only slightly higher GPU memory than Standard RAG, as memory is dominated by the inference model\footnote{Detailed analysis of \textbf{memory overhead} and \textbf{computational overhead} are provided in Appendix~\ref{appx:memory-overhead} and Appendix~\ref{appx:computational-overhead}.}.

For each question, the initial retrieval is performed immediately before generation, and all subsequent stagewise retrieval and synchronization time is included in the end-to-end measurement, reflecting real-world system behavior. As shown in \Cref{latency}, SPS substantially outperforms Self-RAG and Speculative RAG in latency across all five datasets, while remaining comparable to Standard RAG and Pipe-style RAG. SPS achieves up to a 61\% reduction in latency compared to Speculative RAG with the Mixtral-8$\times$7B verifier (on ASQA dataset). This efficiency can be attributed to the parallel design of the retrieval and inference systems, as well as the fact that SPS does not require a larger model for verification.

\Cref{latency} also reports the per-dataset latency of DRAGIN, FLARE-direct, and RaLMSpec. Across PopQA, TriviaQA, PubHealth, and ARC-Challenge, SPS has a mean latency of 5.35\,s, compared with 11.27\,s for DRAGIN, 11.36\,s for FLARE-direct, and 10.83\,s for RaLMSpec. These correspond to mean latency reductions of 52.5\%, 52.9\%, and 50.6\%, respectively, computed before rounding the means. Standard RAG remains slightly faster on this mean (5.31\,s). On ASQA, SPS takes 7.61\,s, compared with 19.69\,s for DRAGIN, 20.94\,s for FLARE-direct, and 15.60\,s for RaLMSpec. Their output lengths and throughput are reported in Appendix~\ref{appx:throughput}, where SPS achieves higher throughput than all three baselines on every dataset.

\subsection{Ablation Studies}
\label{sec:ablation-studies}
We conduct two complementary ablation studies to isolate the sources of SPS's performance gains and latency reduction. First, we evaluate the contribution of staged retrieval, self-consistency selection, and multi-perspective sampling to answer quality. We then decompose per-step latency to quantify the effects of retrieval-generation parallelism, shorter effective context, and self-consistency-based selection.

\subsubsection{Performance Ablation Study}
We conduct performance ablations using the Mistral-7B model on all five datasets to evaluate the contribution of each SPS component. Specifically, we examine (1) staged retrieval, (2) self-consistency selection, and (3) multi-perspective sampling. As shown in \Cref{tab-ablation}, ablating any of these components consistently degrades performance across all benchmarks and metrics, with the most pronounced impact observed when replacing the self-consistency selection mechanism. These results demonstrate that each design choice contributes to the effectiveness of SPS.

\begin{table}[htbp]
\centering
\small
\caption{Ablation study of SPS with Mistral-7B. Numbers in parentheses denote the drop relative to the full SPS.}
\label{tab-ablation}
\resizebox{\textwidth}{!}{%
\begin{tabular}{@{}lccccccc@{}}
\toprule
& \textbf{PopQA} & \textbf{TQA} & \textbf{Pub} & \textbf{ARC} & \multicolumn{3}{c}{\textbf{ASQA}} \\
\cmidrule(lr){6-8}
& \textbf{acc} & \textbf{acc} & \textbf{acc} & \textbf{acc} & \textbf{em} & \textbf{rg} & \textbf{mau} \\
\midrule
\(\text{SPS}_\text{Mistral-7B}\) & 50.11 & 68.12 & 64.35 & 71.76 & 26.84 & 31.52 & 63.81 \\
\midrule
\textit{Staged Retrieval} & & & & & & & \\
\quad Always use question $Q$ to retrieve documents & 47.11 \textcolor{red}{(-3.00)} & 65.46 \textcolor{red}{(-2.66)} & 58.56 \textcolor{red}{(-5.79)} & 66.21 \textcolor{red}{(-5.55)} & 26.38 \textcolor{red}{(-0.46)} & 31.04 \textcolor{red}{(-0.48)} & 60.09 \textcolor{red}{(-3.72)} \\
\midrule
\textit{Self-Consistency Selection} & & & & & & & \\
\quad Randomly select draft chunk & 42.89 \textcolor{red}{(-7.22)} & 62.23 \textcolor{red}{(-5.89)} & 49.44 \textcolor{red}{(-14.91)} & 58.02 \textcolor{red}{(-13.74)} & 25.56 \textcolor{red}{(-1.28)} & 24.29 \textcolor{red}{(-7.23)} & 55.87 \textcolor{red}{(-7.94)} \\
\midrule
\textit{Multi-perspective sampling} & & & & & & & \\
\quad Random sampling to form subsets & 44.60 \textcolor{red}{(-5.51)} & 63.38 \textcolor{red}{(-4.74)} & 54.31 \textcolor{red}{(-10.04)} & 61.86 \textcolor{red}{(-9.90)} & 26.06 \textcolor{red}{(-0.78)} & 30.16 \textcolor{red}{(-1.36)} & 60.73 \textcolor{red}{(-3.08)} \\
\bottomrule
\end{tabular}%
}
\end{table}

\paragraph{Effect of Staged Retrieval. }
To assess the effectiveness of staged retrieval, we replace it with a static retrieval strategy that always uses the original question 
$Q$ to retrieve documents, regardless of the current generation context. As shown in \Cref{tab-ablation}, this modification leads to a consistent drop across all benchmarks: accuracy decreases by 2.66 to 5.79 percentage points on the four short-form and closed-set tasks, and on ASQA, em decreases by 0.46, ROUGE by 0.48, and mauve by 3.72. These results suggest that dynamically updating the retrieval context during generation helps the model access more relevant evidence, which in turn improves both factual correctness and fluency.

\paragraph{Effect of Self-Consistency Selection. }
We further evaluate the impact of the self-consistency-based selection strategy by replacing it with a random choice among the generated draft chunks. This change results in the largest performance degradation among all ablations: accuracy drops by 5.89 to 14.91 percentage points, with the largest declines on PubHealth (-14.91) and ARC-Challenge (-13.74). On ASQA, ROUGE and mauve decrease by 7.23 and 7.94, respectively, together with a 1.28-point drop in em. The large decrease in answer quality confirms the importance of self-consistency filtering in identifying the most semantically reliable draft.

\paragraph{Effect of Multi-Perspective Sampling. }
To examine the role of multi-perspective sampling, we replace it with a random subset sampling strategy. As shown in \Cref{tab-ablation}, this ablation leads to a clear decline in performance, with accuracy reduced by 4.74 to 10.04 percentage points across the four accuracy benchmarks, and em, ROUGE, and mauve on ASQA reduced by 0.78, 1.36, and 3.08, respectively. These results indicate that constructing subsets from diverse perspectives, rather than random sampling, provides more complementary evidence and enhances the robustness of answer generation.

\paragraph{Complementarity of sampling and selection.}
The two ablations above show that multi-perspective sampling and self-consistency selection are complementary rather than individually sufficient. Keeping multi-perspective subsets but selecting drafts at random lowers accuracy by up to 14.91 percentage points, indicating that diverse drafts need a selection step to discard those grounded in less relevant evidence. Keeping self-consistency selection but forming subsets at random lowers accuracy by up to 10.04 percentage points, indicating that agreement is a more reliable signal when it emerges across distinct evidence subsets. Moreover, the staged-retrieval ablation removes staging while retaining both components and still reduces accuracy by 2.66 to 5.79 percentage points, so the gains of SPS cannot be attributed to subset sampling and selection alone.

\subsubsection{Latency Source Breakdown}

The acceleration of SPS primarily stems from three factors:
(1) the parallelism between retrieval and generation,
(2) the shorter effective context enabled by document subset construction, and
(3) the efficiency of the self-consistency selection mechanism.

To clarify where the time savings arise, we provide a per-step latency analysis on PopQA. Retrieval latency includes query encoding, corpus search by embedding similarity, and fetching the top-10 documents. These operations are largely shared across local methods, although queries may use the question alone or also include the accumulated answer.

Generation-stage latency covers the complete method-specific generation branch, beyond token decoding. For Standard RAG, this includes prompt prefill and autoregressive decoding. SPS additionally includes document encoding, clustering and subset sampling, parallel candidate generation, and answer encoding and semantic-consistency selection. Speculative RAG includes draft and rationale generation and verification. Prefill processes the question, retrieved documents, and accumulated answer; decoding produces new tokens autoregressively.

For normalization, we use the average number of 50-token chunks per answer as the number of steps. We record all retrieval and complete generation-stage intervals during each answer, then divide their accumulated durations by the number of steps. Parallel candidates are timed by elapsed wall-clock duration rather than summing their individual runtimes. Per-step values are normalized summaries; end-to-end latency is measured directly, including the initial blocking retrieval and synchronization. Per-step total time is this end-to-end latency divided by the number of steps, rather than the sum or maximum of the per-step components. The stage model in Section~\ref{sec:parallelism} is not applied directly to averaged component times. We fix the generator to \textit{Mistral-7B}; Speculative RAG uses \textit{Mixtral-8$\times$7B} as its verifier. Results are shown in \Cref{tab:latency_breakdown}.

\begin{table}[h]
\centering
\small
\caption{Per-step latency breakdown across RAG methods on PopQA. Steps is the average number of 50-token chunks per answer. Per-step Generation and Retrieval Times are the accumulated durations of each component divided by Steps, and Per-step Total Time is End-to-end Time divided by Steps. For Pipe-style RAG and SPS, which overlap retrieval with generation, Per-step Total Time is therefore below the sum of the two components. All times are reported in seconds (s).}
\label{tab:latency_breakdown}
\begin{tabular}{lccccc}
\toprule
\textbf{Method} & \textbf{Steps} &
\textbf{Per-step} & \textbf{Per-step} &
\textbf{Per-step} & \textbf{End-to-end} \\
& & \textbf{Generation} & \textbf{Retrieval} &
\textbf{Total} & \textbf{Time} \\
& & \textbf{Time} & \textbf{Time} &
\textbf{Time} & \\
\midrule
Standard RAG     & 1.72 & 1.39 & 1.73 & 3.12 & 5.36 \\
Self-RAG         & 1.85 & 2.31 & 2.26 & 4.57 & 8.46 \\
Pipe-style RAG   & 2.01 & 1.45 & 2.78 & 2.78 & 5.59 \\
Speculative RAG  & 2.26 & 2.99 & 2.46 & 5.45 & 12.31 \\
DRAGIN           & 2.07 & 2.10 & 3.95 & 6.05 & 12.53 \\
FLARE-direct     & 2.08 & 2.41 & 3.30 & 5.68 & 11.82 \\
RaLMSpec         & 2.00 & 1.54 & 3.72 & 5.29 & 10.57 \\
SPS              & 2.13 & 1.15 & 2.45 & 2.45 & 5.21 \\
\bottomrule
\end{tabular}
\end{table}

\paragraph{Effect of Parallelism between retrieval and generation.} SPS and Pipe-style RAG overlap retrieval with generation, reducing retrieval waiting time. For stages with concurrent retrieval, latency follows the approximate maximum-of-branches relation in Section~\ref{sec:parallelism}, whereas synchronous execution incurs their sum. This is a main source of the observed latency reduction. A matched comparison with synchronous SPS that removes the one-chunk evidence delay is reported in Appendix~\ref{appx:delayed-retrieval}.

\paragraph{Effect of Shorter context.} SPS gives each candidate five of the ten retrieved documents, reducing its input length relative to Standard RAG and Pipe-style RAG. Shorter contexts reduce prefill and context-dependent attention costs during decoding, while token generation within each candidate remains autoregressive. Consistent with this mechanism, SPS has a lower generation-stage latency (1.15\,s) than Standard RAG (1.39\,s) and Pipe-style RAG (1.45\,s). Generating multiple candidates still increases aggregate computation, as analyzed in Appendix~\ref{appx:computational-overhead}.

\paragraph{Effect of Self-consistency selection.} In the evaluated training-free Speculative RAG configuration, a Mistral-7B drafter generates answers and rationales, and a Mixtral-8$\times$7B verifier scores the candidates. SPS instead uses an embedding model and similarity computation for semantic-consistency selection. Its lower generation-stage latency (1.15\,s versus 2.99\,s) is consistent with this lighter selection mechanism and the avoidance of additional rationale generation. The reported difference reflects both selection overhead and the method-specific generation workflows.

\subsection{Comprehensive Comparison}
We present a comprehensive comparison of different RAG methods across four key dimensions: training requirement, GPU memory usage, inference latency, and answer accuracy. We adopt the same model configurations as used in the latency analysis. For latency and accuracy, we report the average values across four datasets shared by all methods: TriviaQA, PopQA, PubHealth, and ARC-Challenge.
As shown in \Cref{tab:rag_comparison}, our SPS method achieves a strong balance among all evaluated dimensions. \textit{Without any additional training}, SPS improves accuracy by \textbf{54\%} over Standard RAG and \textbf{57\%} over Pipe-style RAG while maintaining nearly the same latency. Compared with the training-free Speculative RAG, SPS achieves a \textbf{57\%} reduction in latency together with a \textbf{33\%} accuracy gain when Speculative RAG uses a Mixtral-8$\times$7B verifier, and a \textbf{19\%} latency reduction together with a \textbf{43\%} accuracy gain when it uses a Mistral-7B verifier. Compared with DRAGIN, FLARE-direct, and RaLMSpec, SPS improves mean accuracy by 17.76, 15.81, and 19.65 percentage points, respectively, while reducing mean latency by approximately 50--53\%. Moreover, our training-free approach reaches \textbf{96\%} of the performance of the fine-tuning-based Self-RAG, which incurs substantially higher latency.

\begin{table}[h]
\centering
\caption{Comprehensive comparison of different RAG methods. Latency and accuracy are averaged over PopQA, TriviaQA, PubHealth, and ARC-Challenge.}
\label{tab:rag_comparison}

\begin{tabular}{lccc}
\toprule
\textbf{RAG Method} &
\textbf{Training} &
\textbf{Latency (s)} &
\textbf{acc (\%)} \\
\midrule
Self-RAG$_{\text{Mistral-7B}}$ & Yes & 8.58 & 66.22 \\
Spec.RAG$_{\text{Mixtral-8$\times$7B},\text{Mistral-7B}}$ & No & 12.44 & 47.92 \\
Spec.RAG$_{\text{Mistral-7B},\text{Mistral-7B}}$ & No & 6.59 & 44.42 \\
Standard RAG$_{\text{Mistral-7B}}$ & No & 5.31 & 41.22 \\
Pipe-Style RAG$_{\text{Mistral-7B}}$ & No & 5.61 & 40.53 \\
DRAGIN$_{\text{Mistral-7B}}$ & No & 11.27 & 45.83 \\
FLARE-direct$_{\text{Mistral-7B}}$ & No & 11.36 & 47.78 \\
RaLMSpec$_{\text{Mistral-7B}}$ & No & 10.83 & 43.94 \\
SPS$_{\text{Mistral-7B}}$ & No & 5.35 & 63.59 \\
\bottomrule
\end{tabular}
\end{table}

\section{Related Works}
\subsection{Retrieval Augmented Generation}
Retrieval-Augmented Generation (RAG) enhances generation quality by retrieving external documents as context, mitigating factual errors and knowledge staleness~\citep{Yu_2025,fan2024surveyragmeetingllms,li2025agenticragdeepreasoning,gupta2024comprehensivesurveyretrievalaugmentedgeneration}. It has demonstrated strong effectiveness in grounding language models with timely and domain-specific information across diverse domains, including legal reasoning~\citep{barron2025bridginglegalknowledgeai}, medical decision support~\citep{10.1145/3696410.3714782}, and enterprise knowledge management~\citep{packowski2024optimizingevaluatingenterpriseretrievalaugmented}. To further improve RAG, a growing line of work explores training or tuning LLMs to better integrate retrieval into generation. Self-RAG~\citep{asai2024selfrag} introduces reflection tokens and trains the model to decide when to retrieve additional information. SAIL~\citep{luo2023sailsearchaugmentedinstructionlearning} fine-tunes LLMs on large-scale web data to improve filtering of irrelevant content and prioritization of useful evidence. Corrective RAG (CRAG)~\citep{yan2024correctiveretrievalaugmentedgeneration} employs a lightweight retrieval evaluator to refine retrieved documents. Toolformer trains LLMs to invoke external APIs, such as search engines, at appropriate times~\citep{schick2023toolformerlanguagemodelsteach}. Another line of work performs dynamic retrieval during generation without additional training. FLARE~\citep{jiang2023activeretrievalaugmentedgeneration} predicts the upcoming sentence and, when it contains low-confidence tokens, uses it as a query to retrieve documents and regenerate the sentence. DRAGIN~\citep{su2024dragindynamicretrievalaugmented} decides when to retrieve based on the model's real-time information needs and formulates queries from the tokens the model attends to. While these methods achieve strong gains in accuracy, they primarily focus on correctness, leaving efficiency aspects such as latency and computational overhead underexplored.

Accelerating RAG has emerged as an active research direction. \citet{jiang2024piperagfastretrievalaugmentedgeneration} propose PipeRAG, which parallelizes retrieval and generation via stale-query prefetching and flexible retrieval intervals. However, it is built on the RETRO encoder–decoder framework~\citep{Borgeaud2021ImprovingLM}, requiring a jointly trained architecture and thus not directly applicable to LLM-based RAG. It also requires additional training and cannot leverage the zero-shot and in-context capabilities of modern decoder-only LLMs. \citet{wang2024speculativeragenhancingretrieval} introduce Speculative RAG, which accelerates generation by drafting candidates with a small model and verifying them with a larger model. \citet{zhang2024acceleratingretrievalaugmentedlanguagemodel} propose RaLMSpec, which accelerates iterative RAG by speculatively retrieving documents from a local cache and verifying them with batched retrieval, preserving the outputs of the original iterative RAG; it therefore reduces retrieval overhead but does not improve answer quality. Nevertheless, most existing approaches either are not LLM-based or rely on task-specific training, incurring substantial computational cost and potential data bias~\citep{wei2025instructrag}. In contrast, SPS is training-free and plug-and-play, keeping the underlying model frozen. By parallelizing retrieval and inference during staged retrieval, it avoids frequent inference stalls and significantly reduces latency.

\subsection{Speculative Decoding}
The goal of Speculative Decoding \citep{10.5555/3327546.3327673,pmlr-v202-leviathan23a,chen2023acceleratinglargelanguagemodel,xia2024unlockingefficiencylargelanguage} is to accelerate LLM inference through a draft-and-verify process. It first uses a smaller draft model to generate multiple future tokens, followed by a larger verification model that evaluates these draft tokens in parallel. The draft model can either be a smaller version from the same series as the verification model \citep{pmlr-v202-leviathan23a,chen2023acceleratinglargelanguagemodel} or identical to the verification model \citep{cai2024medusasimplellminference}. Our method extends the draft-and-verify paradigm from token-level drafting to text chunk-level drafting. Additionally, we design a verification strategy tailored to our system, which leverages the idea of self-consistency to verify candidate answers based solely on their semantic properties, without relying on a larger verification model.

\section{Limitation}

\paragraph{One-chunk evidence delay.}
SPS introduces a one-chunk evidence delay to enable retrieval--generation overlap, incorporating newly retrieved documents in the following chunk. This design trades immediate evidence updates for parallel execution. The corresponding synchronous comparison is reported in Appendix~\ref{appx:delayed-retrieval}.

\paragraph{Computational trade-off.}
SPS uses higher concurrency and additional computation to achieve the observed improvements in latency and answer quality. This resource trade-off is reflected in the memory and computational overhead analyses in Appendices~\ref{appx:memory-overhead} and~\ref{appx:computational-overhead}.

\paragraph{Evidence coverage.}
Each candidate sees only a subset of the retrieved documents, so a document containing decisive evidence may be absent from some candidate contexts. Multi-perspective sampling encourages evidence diversity across candidates but does not guarantee evidence coverage or factual correctness.

\paragraph{Model and retrieval dependencies.}
SPS depends on the underlying generator's capabilities and the accuracy of the initially retrieved information. These dependencies are shared with other RAG methods and remain important factors in overall answer quality.

\section{Conclusion}
This work introduces Staged Parallel Speculation (SPS), a training-free retrieval-augmented generation (RAG) framework designed to balance answer accuracy and inference latency. By integrating staged retrieval, parallel draft generation, and a self-consistency–based selection mechanism, SPS mitigates the sequential bottlenecks inherent in conventional RAG pipelines while preserving strong answer quality. Extensive experiments across multiple benchmarks demonstrate that SPS achieves a compelling trade-off between efficiency and performance, consistently outperforming training-free baselines while remaining competitive with fine-tuning–based methods. SPS is designed for longer, multi-aspect questions, such as comparing several entities or synthesizing evidence from multiple sources, where retrieval needs evolve during generation. For simple factual lookups, Standard RAG with an appropriate, up-to-date source can be sufficient; routing such queries to Standard RAG and adaptively stopping additional stages once an adequate answer is available are natural extensions. Overall, SPS establishes a practical and scalable paradigm for RAG system design, offering an attractive solution for real-world deployments under stringent latency constraints.

\subsubsection*{Broader Impact Statement}
This paper presents work whose primary goal is to advance the field of machine learning by improving the efficiency and practicality of retrieval-augmented generation systems. Our proposed method focuses on reducing inference latency without requiring additional training or model modification, which may benefit real-world deployments of large language models under resource and latency constraints. While such improvements can broadly support applications in information access and decision support, we do not identify any specific negative societal impacts uniquely arising from this work beyond those commonly associated with large language models.

\subsubsection*{Acknowledgments}
We thank the anonymous reviewers and the Action Editor for their constructive feedback, which helped improve this paper. This work was supported in part by the U.S. National Science Foundation (NSF) through grants 2313110 and 2132700.

\bibliography{main}
\bibliographystyle{tmlr}

\clearpage
\appendix

\section{Additional Experimental Results}
\label{appx:additional-experimental-results}

\subsection{Hyperparameter Selection}
\label{appx:hyperparameter}
\subsubsection{Effect of Chunk Size}
\begin{figure}[htbp]
  \centering
  \begin{subfigure}[t]{0.48\linewidth}
    \centering
    \includegraphics[width=\linewidth]{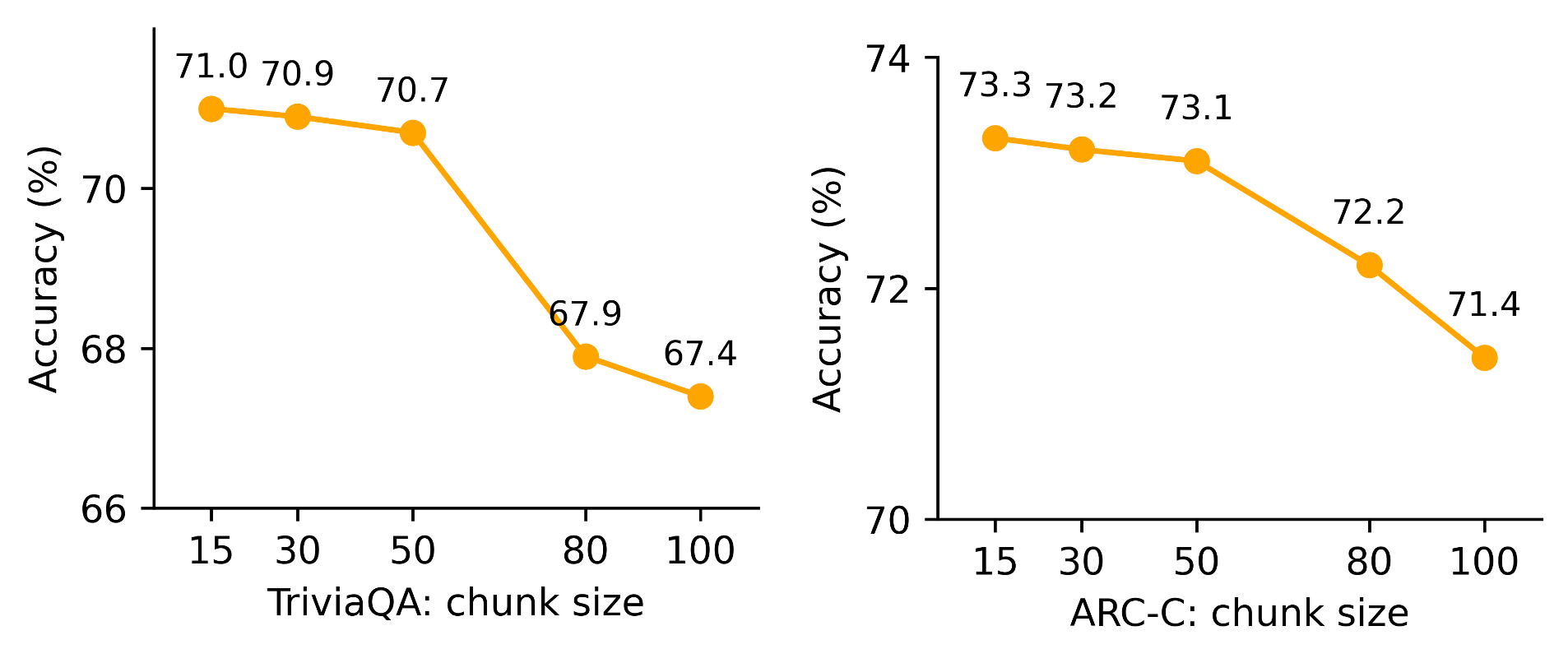}
    \caption{Accuracy under different chunk sizes with $m=5$, $k=5$, and top-10 retrieval.}
    \label{chunk-fig:a}
  \end{subfigure}
  \hfill
  \begin{subfigure}[t]{0.48\linewidth}
    \centering
    \includegraphics[width=\linewidth]{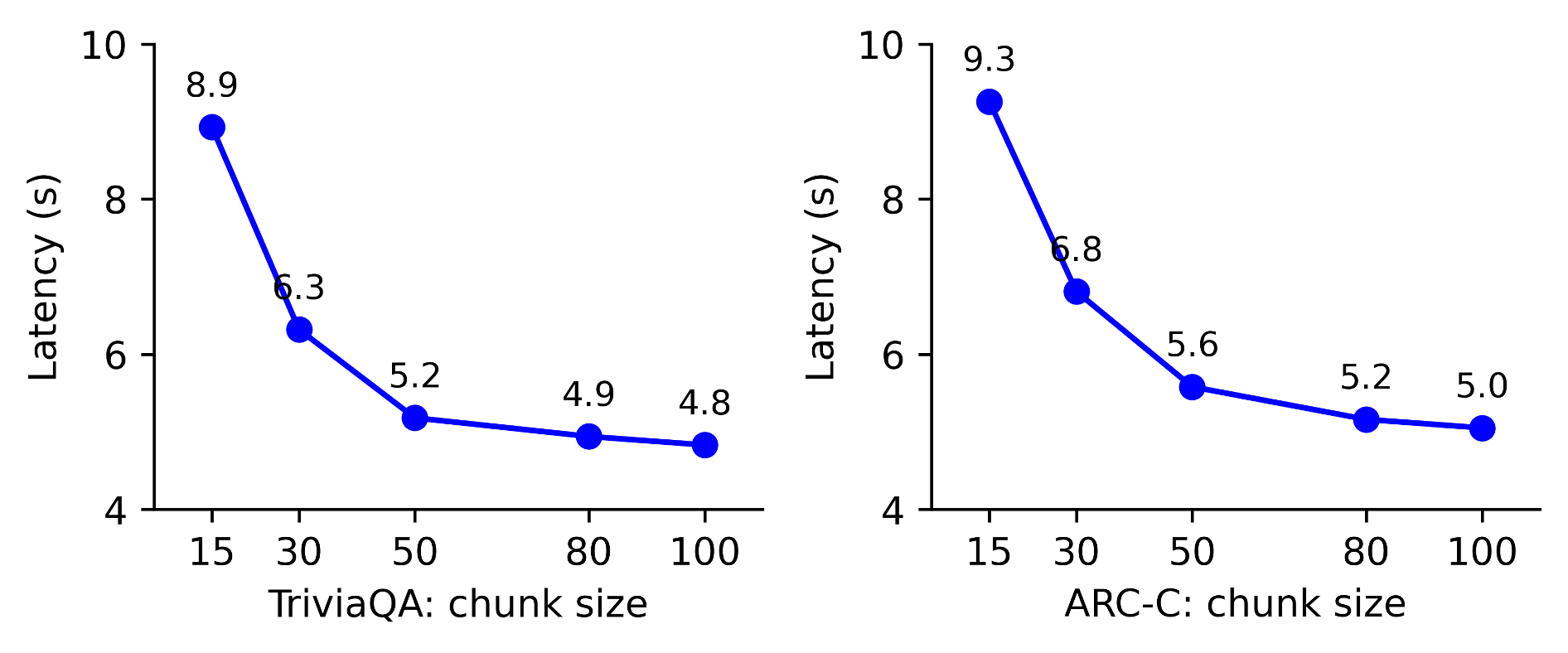}
    \caption{Latency under different chunk sizes with $m=5$, $k=5$, and top-10 retrieval.}
    \label{chunk-fig:b}
  \end{subfigure}
  \caption{Performance analysis (a) and latency analysis (b) of SPS$_{\text{Mistral-Instruct-7B}}$ with different chunk size setting on TriviaQA and ARC-Challenge.}
  \label{fig:chunksize}
\end{figure}

As shown in \Cref{fig:chunksize}, the choice of chunk size affects both performance and system latency. In our framework, the chunk size determines how frequently we perform staged document retrieval and self-consistency-based draft chunk selection. A smaller chunk size results in more frequent selection steps, which improves answer quality by allowing finer-grained control and more timely updates of retrieved context. However, it also increases latency due to the repeated need to encode and compare multiple draft answers.
Conversely, a larger chunk size reduces computational overhead and improves efficiency, but delays both retrieval updates and draft selection, which can hurt performance. Therefore, there exists a trade-off between responsiveness and quality. In our experiments, we find that a chunk size of 50 strikes a good balance, yielding strong performance while keeping latency low.

\subsubsection{Effect of Draft Number and Document Subset Size}
\begin{figure}[h]
  \centering
  \begin{subfigure}[t]{0.48\linewidth}
    \centering
    \includegraphics[width=\linewidth]{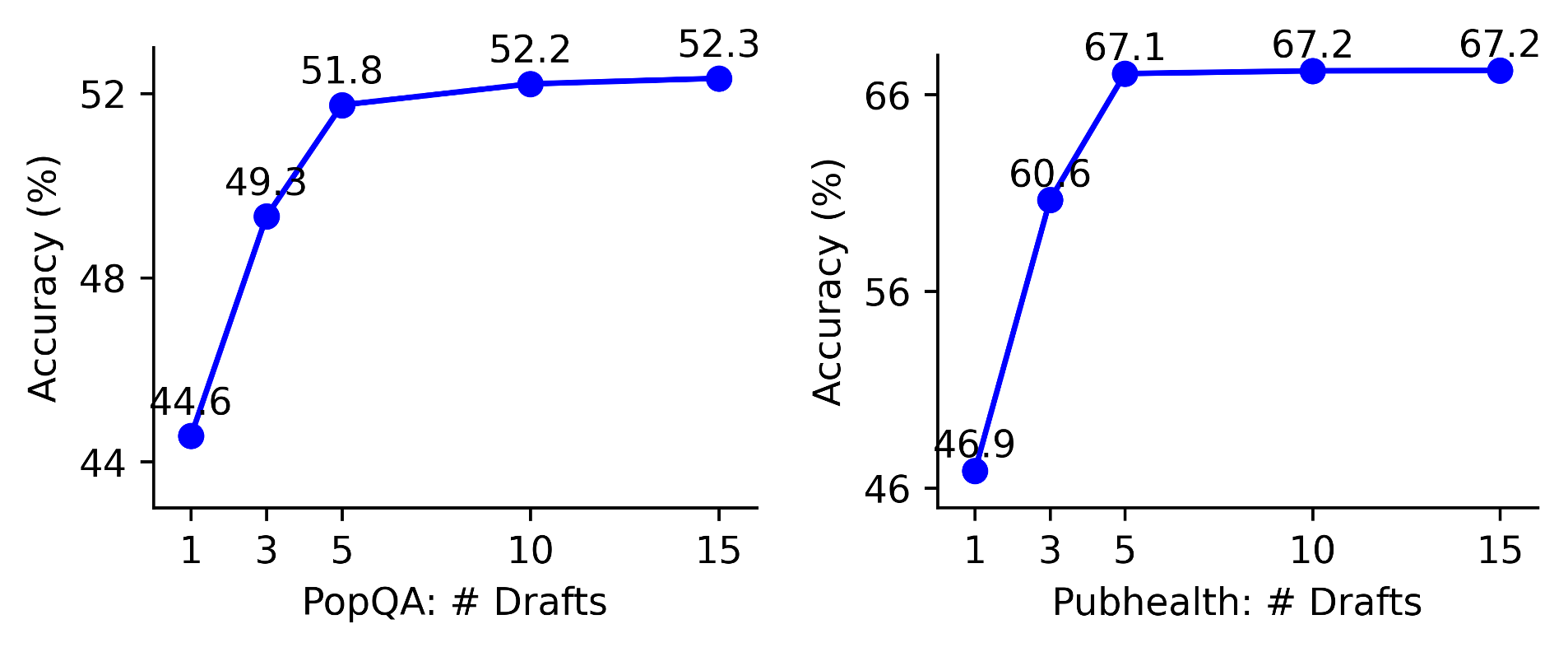}
    \caption{Accuracy with different numbers of drafts, where each subset contains 5 documents. Top-10 documents are retrieved.}
    \label{draftsize-fig:a}
  \end{subfigure}
  \hfill
  \begin{subfigure}[t]{0.48\linewidth}
    \centering
    \includegraphics[width=\linewidth]{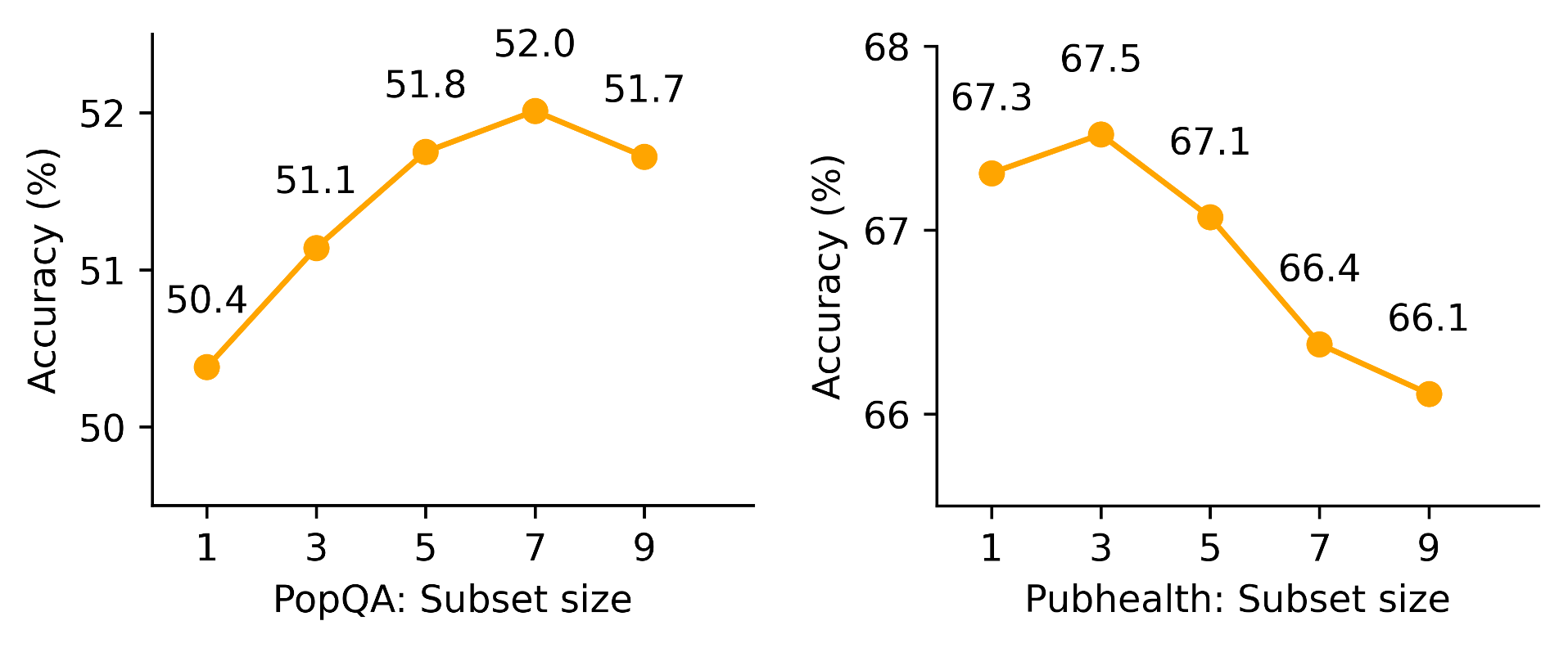}
    \caption{Accuracy with different subset sizes, generating 5 drafts per question. Top-10 documents are retrieved.}
    \label{subsetsize-fig:b}
  \end{subfigure}
  \caption{Performance analysis of SPS$_{\text{Mistral-Instruct-7B}}$ with (a) different numbers of drafts, and (b) different supporting document subset size on PopQA and PubHealth.}
  \label{fig:draft and subset}
\end{figure}

\paragraph{Increasing the number of draft chunks per retrieval-generation stage generally leads to improved answer quality. }We conduct experiments under a fixed retrieval setup—retrieving the top-10 documents and setting $k=5$—while varying the number of drafts. As shown in \Cref{draftsize-fig:a}, we observe a consistent improvement in accuracy as the number of drafts increases. This is because a larger number of drafts allows the model to explore a wider range of document subsets, thereby making more effective use of the retrieved evidence. Moreover, our framework supports launching multiple RAG drafter instances to generate these drafts in parallel, enabling scalability without introducing additional latency.

\paragraph{Subset Size Does Not Uniformly Improve Performance. }As shown in \Cref{subsetsize-fig:b}, increasing the subset size does not necessarily lead to better performance, and its effect largely depends on the characteristics of the dataset. In the case of PopQA, retrieved documents are relatively short, and questions often target specific factual details—e.g., asking about a person's profession or the capital of a country. In such settings, increasing the subset size helps include more relevant information, which benefits answer generation.
In contrast, for PubHealth, the retrieved documents tend to be significantly longer, and the task requires verifying whether the evidence supports a given health claim. In this case, a larger subset size may introduce excessive redundancy and irrelevant content, which can overwhelm the model or increase the reasoning complexity. As a result, performance may degrade due to the model being lost in the middle \citep{liu2023lostmiddlelanguagemodels} of too much information.

\FloatBarrier
\subsection{Effect of Instruction Tuning}
\label{appx:instruction-tuning}
Although SPS performs well in a training-free setting, we also evaluate it with the instruction-tuned Mistral-Instruct-7B model under the same hyperparameter configuration as in the main results. As shown in \Cref{tab-instr-tuning-multi}, instruction tuning consistently improves performance across datasets, with gains observed in accuracy on PopQA, TQA, Pub, and ARC, as well as in all three ASQA metrics. This confirms that instruction tuning remains effective for further enhancing our method.

\begin{table}[h]
\caption{Effect of Instruction Tuning across datasets.}
\label{tab-instr-tuning-multi}
\begin{center}
\begin{tabular}{lcccccccc}
\toprule
& PopQA & TQA & Pub & ARC & \multicolumn{3}{c}{ASQA} \\
\cmidrule(lr){6-8}
& (acc) & (acc) & (acc) & (acc) & (em) & (rg) & (mau) \\
\midrule
SPS$_{\text{Mistral-7B}}$ & 50.11  & 68.12 & 64.35   & 71.76   & 26.84   & 31.52   & 63.81 \\
SPS$_{\text{Mistral-Instruct-7B}}$ & 51.75 & 70.66 & 67.07 & 73.12 & 27.66 & 32.89 & 66.43 \\
\bottomrule
\end{tabular}
\end{center}
\end{table}

\FloatBarrier
\subsection{Scalability to Larger Models}
\label{appx:larger-model-results}
To test whether our SPS method is equally effective on larger models, we tested it on Mixtral-8$\times$7B on PopQA, TriviaQA, ARC-Challenge, PubHealth datasets. As \Cref{tab:larger-model} shows, our method achieved further improvements in accuracy with the larger model, demonstrating the robustness of the SPS method across different model scales.

\begin{table}[h]
\centering
\small
\caption{Performance of SPS on larger model.}
\label{tab:larger-model}
\begin{tabular}{lcccc}
\toprule
\textbf{Method} & \textbf{PopQA} & \textbf{TQA} & \textbf{Pub} & \textbf{ARC} \\
\midrule
SPS (Mistral-7B)        & 50.11 & 68.12 & 64.35 & 71.76 \\
SPS (Mixtral-8$\times$7B) & 54.20 & 71.03 & 70.97 & 76.93 \\
\bottomrule
\end{tabular}
\end{table}

\FloatBarrier
\subsection{Effect of Delayed Retrieval: Parallel versus Synchronous SPS}
\label{appx:delayed-retrieval}

\paragraph{Matched synchronous variant.}
We compare parallel SPS with a synchronous variant that removes the one-chunk evidence delay. Both versions use the same Mistral-7B generator, Contriever-MS MARCO retriever, greedy decoding, 50-token chunk size, top-10 retrieval, document-subset construction, and semantic-consistency selection rule. Both construct five subsets of five documents and generate the five candidate chunks in parallel. After the initial retrieval, synchronous SPS blocks on retrieval using the question and the latest selected answer prefix before each subsequent chunk, then immediately uses the returned documents to generate that chunk. Thus, synchronization applies to retrieval and generation; candidate generation remains parallel in both versions. The query-construction and subset-construction procedures are fixed, but the resulting queries, retrieved documents, and generated answers may differ between executions.

\begin{table}[htbp]
\centering
\small
\setlength{\tabcolsep}{4pt}
\caption{Answer quality of SPS (parallel, one-chunk evidence delay) and Sync. SPS (synchronous, no evidence delay). All scores are on a 0--100 scale. As in the main results table, em, rg, and mau denote str-em, ROUGE-L, and MAUVE. Parentheses report Sync. SPS minus SPS (red for increases and blue for decreases), in percentage points for accuracy and score points for ASQA.}
\label{tab:sps-synchronous-quality}
\begin{tabular}{@{}l*{7}{r@{\hspace{2pt}}l}@{}}
\toprule
Method & \multicolumn{2}{c}{PopQA} & \multicolumn{2}{c}{TQA} & \multicolumn{2}{c}{Pub} & \multicolumn{2}{c}{ARC} & \multicolumn{6}{c}{ASQA} \\
\cmidrule(lr){10-15}
 & \multicolumn{2}{c}{acc} & \multicolumn{2}{c}{acc} & \multicolumn{2}{c}{acc} & \multicolumn{2}{c}{acc} & \multicolumn{2}{c}{em} & \multicolumn{2}{c}{rg} & \multicolumn{2}{c}{mau} \\
\midrule
SPS & 50.11 & & 68.12 & & 64.35 & & 71.76 & & 26.84 & & 31.52 & & 63.81 & \\
Sync. SPS & 50.61 & \textcolor{red}{\footnotesize ($+0.50$)} & 68.51 & \textcolor{red}{\footnotesize ($+0.39$)} & 64.34 & \textcolor{blue}{\footnotesize ($-0.01$)} & 71.67 & \textcolor{blue}{\footnotesize ($-0.09$)} & 27.26 & \textcolor{red}{\footnotesize ($+0.42$)} & 31.83 & \textcolor{red}{\footnotesize ($+0.31$)} & 64.17 & \textcolor{red}{\footnotesize ($+0.36$)} \\
\bottomrule
\end{tabular}
\end{table}

\paragraph{Answer quality.}
\Cref{tab:sps-synchronous-quality} shows small absolute changes when the evidence delay is removed. Accuracy increases on PopQA and TriviaQA by 0.50 and 0.39 percentage points, respectively, and decreases on PubHealth and ARC-Challenge by 0.01 and 0.09 percentage points. On ALCE-ASQA, synchronous SPS improves str-em, ROUGE-L, and MAUVE by 0.42, 0.31, and 0.36 score points, respectively.

\begin{table}[htbp]
\centering
\small
\caption{End-to-end latency of parallel and synchronous SPS. Latency includes retrieval and generation. The relative increase is $(L_{\mathrm{sync}}-L_{\mathrm{parallel}})/L_{\mathrm{parallel}}\times100\%$.}
\label{tab:sps-synchronous-latency}
\begin{tabular}{lrrrr}
\toprule
Dataset & Parallel SPS (s) & Synchronous SPS (s) & Increase (s) & Increase (\%) \\
\midrule
PopQA & 5.21 & 7.58 & 2.37 & 45.49 \\
TriviaQA & 5.18 & 7.57 & 2.39 & 46.14 \\
PubHealth & 5.44 & 7.99 & 2.55 & 46.88 \\
ARC-Challenge & 5.58 & 8.24 & 2.66 & 47.67 \\
ALCE-ASQA & 7.61 & 11.29 & 3.68 & 48.36 \\
\bottomrule
\end{tabular}
\end{table}

\paragraph{Latency trade-off.}
As shown in \Cref{tab:sps-synchronous-latency}, removing the evidence delay increases end-to-end latency by 45.49--48.36\%, with an unweighted mean increase of 46.91\% across the five datasets. This pattern is consistent with the per-step latency breakdown in \Cref{tab:latency_breakdown}: parallel SPS overlaps retrieval (2.45\,s) with generation (1.15\,s), whereas synchronous SPS must wait for retrieval to complete before generation. The results support retrieval--generation overlap as a main source of the latency savings, with only small changes in the reported answer-quality scores.

\FloatBarrier
\section{Memory overhead analysis}
\label{appx:memory-overhead}
Memory consumption in our setup is primarily dominated by model allocation, while KV cache contributes a relatively small portion in practice. Although KV cache scales with sequence length and batch size, in our experimental setting each retrieved document is short (approximately 100 tokens), and the total context length remains moderate. As a result, the KV cache footprint is limited, and empirical measurements show that model allocation remains the dominant factor.

The allocated model sizes are: \textit{Mistral-7B (13.50 GB)} and \textit{Mixtral-8×7B (27.03 GB)}. We further measured the actual runtime memory usage (Speculative RAG and SPS both use batch inference).

\begin{table}[h]
\centering
\caption{Memory usage of different RAG methods.}
\label{tab:memory-usage}
\begin{tabular}{l c}
\toprule
\textbf{RAG Method} & \textbf{Memory (GB)} \\
\midrule
Standard RAG (Mistral-7B) & 13.81 \\
Self-RAG (Mistral-7B) & 14.24 \\
Pipe-style RAG (Mistral-7B) & 13.86 \\
Speculative RAG (Mixtral-8$\times$7B, Mistral-7B) & 41.85 \\
SPS (Mistral-7B) & 14.37 \\
\bottomrule
\end{tabular}
\end{table}

From these results, we observe that:
\begin{itemize}
    \item Compared to Standard RAG, the memory overhead introduced by additional LLM calls in SPS is $14.37-13.81 = 0.56$ GB, which is negligible relative to the overall LLM memory footprint.
    \item Our memory usage is comparable to Self-RAG, and far lower than standard Speculative RAG.
\end{itemize}

Overall, model loading dominates memory consumption, not the extra LLM calls, as batch inference effectively amortizes this overhead.

\section{Token length and throughput analysis}
\label{appx:throughput}

We compute end-to-end throughput as average output token length divided by the mean end-to-end latency in \Cref{latency}, including both retrieval and generation time. A chunk size of 50 tokens is used for chunk-based methods. The results are reported in \Cref{tab:throughput}.
Overall, SPS tends to generate longer output sequences, as its staged retrieval mechanism conducts multiple retrieval rounds, thereby incorporating more diverse and informative content into the final response. Speculative RAG also shows relatively longer outputs, since its design often includes additional rationale generation. DRAGIN, FLARE-direct, and RaLMSpec produce outputs of moderate length, but their repeated sequential retrievals limit their throughput to roughly 7--12 tokens/s. In contrast, SPS not only produces more comprehensive answers but also consistently achieves significantly higher throughput than all other methods, underscoring its efficiency advantage.

\begin{table}[h]
\small
\centering
\caption{Average output token length and end-to-end throughput across datasets. Throughput is computed using the mean latency in \Cref{latency}.}
\label{tab:throughput}

\resizebox{\columnwidth}{!}{
\begin{tabular}{l l c c c c c c c c}
\toprule
\textbf{Dataset} & \textbf{Metric} & \makecell{Std.RAG\\(Mistral-7B)} & \makecell{Self-RAG\\(Mistral-7B)} & \makecell{Pipe-style RAG\\(Mistral-7B)} & \makecell{Spec.RAG\\(8$\times$7B, 7B)} & \makecell{DRAGIN\\(Mistral-7B)} & \makecell{FLARE-direct\\(Mistral-7B)} & \makecell{RaLMSpec\\(Mistral-7B)} & \makecell{SPS\\(Mistral-7B)} \\
\midrule
PopQA & Avg. Token Length & 85.8 & 92.5 & 100.4 & 113.1 & 103.5 & 103.9 & 98.7 & 106.7 \\
 & Throughput (tokens/s) & 16.01 & 10.93 & 17.96 & 9.19 & 8.26 & 8.79 & 9.33 & 20.48 \\
\midrule
TriviaQA & Avg. Token Length & 82.1 & 91.3 & 95.3 & 108.4 & 97.4 & 102.8 & 96.9 & 105.0 \\
 & Throughput (tokens/s) & 15.94 & 10.40 & 17.85 & 9.16 & 8.97 & 9.87 & 9.71 & 20.27 \\
\midrule
PubHealth & Avg. Token Length & 101.5 & 103.9 & 116.2 & 132.3 & 120.1 & 126.3 & 113.7 & 129.6 \\
 & Throughput (tokens/s) & 18.06 & 11.79 & 20.10 & 10.54 & 11.59 & 10.70 & 9.59 & 23.82 \\
\midrule
ARC-C & Avg. Token Length & 90.6 & 96.2 & 109.3 & 117.1 & 108.4 & 115.4 & 105.1 & 114.6 \\
 & Throughput (tokens/s) & 17.80 & 11.62 & 19.08 & 8.97 & 9.60 & 10.12 & 9.64 & 20.54 \\
\midrule
ASQA & Avg. Token Length & 123.7 & 125.6 & 142.4 & 175.2 & 148.6 & 156.6 & 150.9 & 163.5 \\
 & Throughput (tokens/s) & 16.43 & 10.25 & 17.89 & 8.98 & 7.55 & 7.48 & 9.67 & 21.48 \\
\bottomrule
\end{tabular}
}
\end{table}

\section{Computational overhead analysis}
\label{appx:computational-overhead}
We computed the actual input/output tokens for different RAG methods on PopQA, and derived FLOPs using the Mistral family configuration (hidden size = 4096, intermediate size = 14336). The results are detailed in \Cref{tab:flops}.

\begin{table}[h]
\centering
\caption{Token statistics and estimated FLOPs across different RAG methods on PopQA. FLOPs are computed based on the Mistral family models configuration and reported in units of $10^{13}$.}
\label{tab:flops}
\resizebox{\columnwidth}{!}{
\begin{tabular}{l c c c}
\toprule
\textbf{RAG Method} & \textbf{Input Tokens} & \textbf{Output Tokens} & \textbf{FLOPs} $(\times 10^{13})$ \\
\midrule
Standard RAG (Mistral-7B) & 1459 & 86 & 1.94 \\
Standard RAG + Self-Consistency (Mistral-7B) & 7295 & 87 $\times$ 5 & 9.71 \\
Pipe-style RAG (Mistral-7B) & 2612 & 100 & 3.57 \\
Self-RAG (Mistral-7B) & 2014 & 93 & 2.71 \\
DRAGIN (Mistral-7B) & 5098 & 104 & 6.88 \\
FLARE-direct (Mistral-7B) & 3867 & 104 & 5.21 \\
RaLMSpec (Mistral-7B) & 5864 & 99 & 7.58 \\
Spec.\ RAG (Mixtral-8$\times$7B, Mistral-7B) & 3725 (draft) + 4290 (verify) & 113 $\times$ 5 & 14.78 \\
Spec.\ RAG (Mistral-7B, Mistral-7B) & 3725 (draft) + 4281 (verify) & 111 $\times$ 5 & 13.52 \\
SPS (Mistral-7B) & 7823 & 107 $\times$ 5 & 12.61 \\
\bottomrule
\end{tabular}
}
\end{table}

These results show that although SPS incurs higher FLOPs than baselines like Standard RAG, it still remains lower than Speculative RAG (for both small and large verifier models). This highlights the key trade-off of our method: SPS incurs moderately higher computation to deliver lower latency and higher accuracy, while still maintaining a lower overall cost than Speculative RAG. Its efficiency stems from avoiding the generation of additional rationales and replacing verifier-based checking with a lightweight self-consistency selection mechanism.

\section{Experimental Details}
\label{exp-details}
\subsection{Task details}
\textbf{Closed-set QA.} PubHealth and ARC-Challenge are closed-set QA tasks. PubHealth is a fact verification dataset requiring models to classify claims as supported or not based on medical evidence. ARC-Challenge is a multiple-choice science QA benchmark sourced from standardized tests. For both datasets, we use accuracy as the primary metric and determine whether the gold answer appears in the model-generated output.

\textbf{Short-form QA.} TriviaQA and PopQA are open-domain QA benchmarks that require models to answer factual questions using retrieved documents. TriviaQA consists of naturally occurring questions from trivia sources, while PopQA emphasizes rare-entity coverage by focusing on long-tail Wikipedia questions. For both datasets, we evaluate whether the generated answer includes the gold reference answer, following \citet{mallen-etal-2023-trust,schick2023toolformerlanguagemodelsteach}.

\textbf{Long-form QA.} ALCE-ASQA is a long-form question answering benchmark where models are required to produce multi-sentence answers grounded in retrieved evidence. We adopt standard metrics from prior work to evaluate different aspects of model performance, including correctness (string exact match and ROUGE-L~\citep{lin-2004-ROUGE}), fluency (via MAUVE \citep{pillutla2021mauve}).

\subsection{Retrieval setup details}
\label{appx:retrieval-settings}
For locally evaluated methods, we use Contriever-MS MARCO\footnote{\url{https://github.com/facebookresearch/atlas}} over the 2018 English Wikipedia corpus (over 21 million passages), retrieving the top-10 documents. Original settings differ: Self-RAG defaults to top-5 retrieval, with a newer Wikipedia snapshot for PopQA, supplementary web retrieval for some tasks, and GTR-XXL for ASQA~\citep{asai2024selfrag}. Speculative RAG retrieves using the original question and generates five drafts from two-document subsets of the top-10 results on TriviaQA, PopQA, PubHealth, and ARC-Challenge~\citep{wang2024speculativeragenhancingretrieval}. Our shared local retriever, corpus, and retrieval count therefore differ from some published configurations; cited results retain their source-specific settings (Section~\ref{sec:baselines}).

\paragraph{RaLMSpec configuration.} RaLMSpec retrieves every 50 tokens to match our chunk size, whereas its original document-level evaluation used a four-token interval. A speculative retrieval passes verification only if all ten documents match the corpus retrieval in both content and order. We retain prefetching, the OS3 adaptive speculation-stride scheduler, and asynchronous verification. Because verification requires an exact match of all ten documents, rollbacks are frequent in this setting, and each rollback requires regenerating the affected output, which increases latency. RaLMSpec is therefore better suited to settings that retrieve only a few documents, where speculative retrievals are more likely to pass verification.

\subsection{Evaluation details}
For TriviaQA, PopQA, PubHealth, and ARC-Challenge, we use accuracy as the primary evaluation metric. Specifically, we determine whether the gold answer appears in the model-generated output. For ALCE-ASQA, we adopt the official evaluation script\footnote{\url{https://github.com/princeton-nlp/ALCE}} released with the dataset, which computes exact match, ROUGE, and MAUVE scores based on the generated long-form answers.

\subsection{Task-specific Prompts}
\label{appx:tasks-prompts}
We follow Self-RAG's task descriptions as closely as possible~\citep{asai2024selfrag}, while retaining method-specific instructions such as Speculative RAG's rationale-generation and verification prompts~\citep{wang2024speculativeragenhancingretrieval}. \Cref{tab-prompt} lists the dataset-level task instructions.

\begin{table}[h]
\caption{Dataset-level task instructions used during zero-shot evaluations.}
\label{tab-prompt}
\crefalias{tab-prompt}{table}
\centering
\small
\resizebox{\columnwidth}{!}{
\begin{tabular}{l p{12cm}}
\hline
\textbf{Dataset} & \textbf{Instruction} \\
\hline

TriviaQA & 
Use the evidence documents to answer the following question. If the documents do not provide enough information, try to answer with your own knowledge and clearly indicate that this is not directly supported by the documents.
\\
\hline

PopQA & 
Use the evidence documents to answer the following question. If the documents do not provide enough information, try to answer with your own knowledge and clearly indicate that this is not directly supported by the documents.
\\
\hline

ARC-Challenge & 
Use the evidence documents to answer the following choice question.

Given four answer candidates, A, B, C and D, choose the best answer choice.  \\
\hline
PubHealth & Given the following claim and a set of evidence documents, determine whether the claim is:

- SUPPORTS (evidence clearly supports the claim)

- REFUTES (evidence clearly contradicts the claim)

Please reason carefully based only on the provided evidence. Do not use any external knowledge. \\
\hline
ASQA  & Write a clear, informative, and balanced answer to the following question, based on the documents below.

If the question is ambiguous or has multiple interpretations, explain the possible answers based on the context provided.
 \\
\hline
\end{tabular}
}
\end{table}

\clearpage
\section{A simple example of staged retrieval}
\label{appx:staged-retrieval-example}
A single question posed to large language models may span multiple topics. In traditional RAG frameworks, document retrieval is performed only once before answer generation begins. As a result, the retrieved documents may fail to cover all relevant subtopics or domain-specific information required to generate a comprehensive response. In contrast, periodic retrieval enables the system to retrieve new documents at intermediate stages of generation, after each topic-specific segment is produced. This allows the retrieval process to remain closely aligned with the current focus of the response, ensuring that each part of the answer is supported by highly relevant information. Consequently, periodic retrieval significantly improves the factual coverage and coherence of the generated answers.

\begin{figure}[h]
  \centering
  \includegraphics[width=\linewidth]{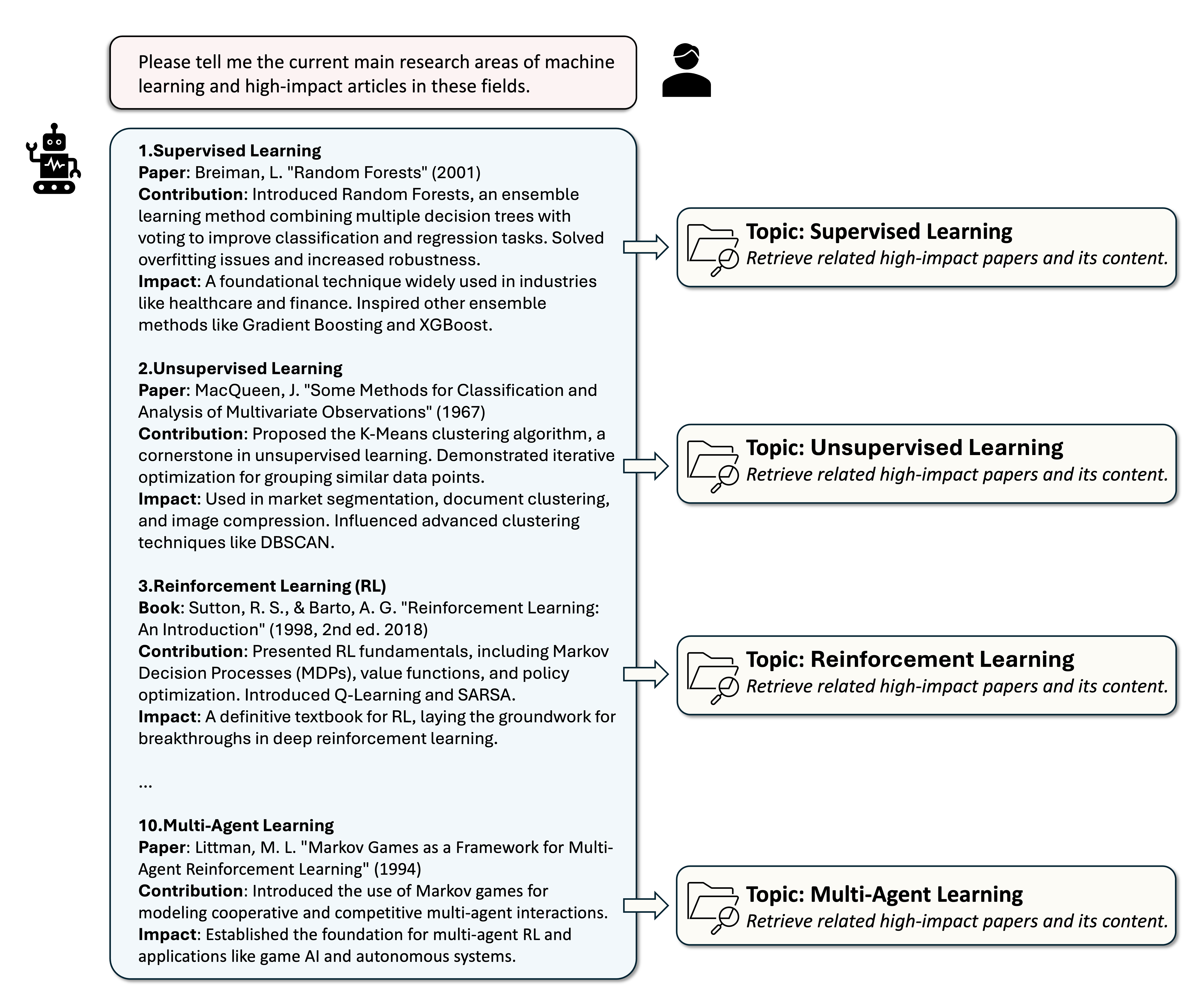}  
  \caption{A simple example of staged retrieval.}
  \label{staged retrieval}
\end{figure}

\clearpage
\section{Case Study}
\label{appx:case-study}
\lstset{
  basicstyle=\linespread{0.9}\selectfont\ttfamily\footnotesize,
  breaklines=true,
  breakatwhitespace=false,
  breakindent=0pt,
  breakautoindent=false,
  frame=single,
  backgroundcolor=\color{gray!5},
  numbers=none,
  xleftmargin=1em,
  framexleftmargin=1em,
  columns=fullflexible,
  keepspaces=true,
  showspaces=false,
  showtabs=false,
  showstringspaces=false,
  aboveskip=1ex,
  belowskip=1ex
}

\begin{lstlisting}[language=]

=============================== Prompt ===============================
##Instruction:
Write a clear, informative, and balanced answer to the following question, based on the documents below. If the question is ambiguous or has multiple interpretations, explain the possible answers based on the context provided.


##Question:
Who's the highest paid nba player 2017?

##Retrieval Documents:

1. Highest-paid NBA players by season 

has earned on a 1 year contract, Jordan also holds the record for the second largest 1 year contract at $30,140,000 in the 1996-97 season. Kobe Bryant become just the second player to reach this milestone when the 2013-14 season began. LeBron James became the third in the 2016-17 season. Stephen Curry became the first player to eclipse $40-Million per year when he signed a record 5-year contract worth $201-Million in 2017, starting with $34,682,550 in the 2017-18 season and ending with the largest earnings in the 2021-22 season with a record payout of $45,780,966.

2. NBA salary cap
signed the contract once the NBA's free agency moratorium ended on July 6, 2017. Shortly thereafter, James Harden agreed on a DVPE with the Rockets. At the time of signing, his current contract had two years remaining with total pay of $59 million; the extension will add another $170 million over four seasons, ending in 2022-23. The next supermax signing was that of John Wall, who agreed later in July to a four-year, $170 million extension that will start in 2019-20. In late September, Russell Westbrook became the fourth and final supermax signing of the 2017 offseason, signing a five-year,

...

10. Chris Paul
a 112-102 win. He also had 10 assists and seven rebounds. In Game 5 of the Western Conference Finals, Paul injured his hamstring late in the game as the Rockets went up 3-2 in the series against the Warriors. With Paul out for Games 6 and 7, the Rockets were eliminated from the playoffs with back-to-back losses.On July 8, 2018, Paul signed a four-year, $160 million maximum contract extension with the Rockets. Paul received a two-game suspension early in the 2018-19 season for his involvement in an on-court fight against the Los Angeles Lakers on October 20. Additionally, Paul

=========================== Cluster results ===========================
K-means clustering...
Group1:[1,3] 
Group2:[2,4]
Group3:[5,7]
Group4:[6,10]
Group5:[8,9]
========================== generate subsets ==========================
Sample from each group...
Subset1:[1,2,5,6,8]
Subset2:[1,4,7,10,9]
Subset3:[3,4,7,6,8]
Subset4:[1,2,7,10,9]
Subset5:[3,4,5,6,9]

======================== generate draft chunks ========================
1.Based on the information provided in the documents, the highest paid NBA player in 2017 could be LeBron James,Stephen Curry, or James Harden. LeBron became only the third player ever to surpass the $30 million single season threshold during the 2016-17 campaign, putting him at the top of that year's payroll list...

2.Based on the information provided in the documents, the highest-paid NBA player in 2017 could be LeBron James, Stephen Curry, or James Harden. LeBron became only the third player ever to surpass the $30-million single-season threshold during the 2016-17 campaign, putting him at the top of that year's payroll list...

3.Based on the documents, the highest-paid NBA player in 2017, by actual 2017-18 salary, was Stephen Curry, whose record-setting five-year $201-million super-max began paying him $34,682,550 that October. He was the first player ever to eclipse $40-million per year, setting a new standard for league earnings...

4.Based on the information provided in the documents, the highest-paid NBA player in 2017 could be LeBron James, Stephen Curry, or James Harden. LeBron became only the third player ever to surpass the $30-million single-season threshold during the 2016-17 campaign, putting him at the top of that year's payroll list...

5. Based on the available documents, the highest-paid NBA player in 2017, when counting the 2016-17 season salary, was LeBron James, who became the third man in history to top $30 million for a single season and finished that campaign as the league's biggest earner before free agency began in July that year...


--
Based on semantic similarity select chunk 1 and continue generating...

...

======================== generate final answer ========================
##Response:
Based on the information provided in the documents, the highest-paid NBA player in 2017 could be LeBron James, Stephen Curry, or James Harden. LeBron became only the third player ever to surpass the $30-million single-season threshold during the 2016-17 campaign, putting him at the top of the pay scale as that season ended. Shortly after the 2017 free-agency moratorium lifted, Stephen Curry signed a record five-year, $201 million contract whose first-year payout-$34,682,550 in 2017-18, which made him the first player to eclipse $40 million per season. Days later, James Harden agreed to a four-year, $170 million extension with Houston, part of a package totaling roughly $228 million in guaranteed money, the largest deal inked that calendar year.

The documents do not provide a single, definitive salary table for 2017, but they do note a soft salary cap of $99 million and a luxury-tax line of $119 million for the 2017-18 season. Therefore, depending on whether one emphasizes salary already earned, the first paycheck of the new season, or the biggest contract signed, any of these three stars can reasonably be called the highest-paid NBA player of 2017.



\end{lstlisting}

\end{document}